%% file: main.tex
\documentclass[10pt,twocolumn,letterpaper]{article}

\usepackage{paper_layout}

\input{preamble}
\usepackage{microtype}
\definecolor{paperblue}{rgb}{0.21,0.49,0.74}
\usepackage[pagebackref,breaklinks,colorlinks,allcolors=paperblue]{hyperref}

\usepackage{tabularx}
\usepackage{colortbl}
\definecolor{oursbg}{RGB}{235,245,235}
\usepackage{multirow}

\title{Beyond Spatial Smoothing: Aligning Transcriptomic Heterogeneity for Gene Expression Prediction from Histopathology}

\author{
Zhuoyan Ge\textsuperscript{1}\quad
Sinuo Xu\textsuperscript{1}\quad
Dexuan He\textsuperscript{1}\quad
Weidi Xie\textsuperscript{1,}\textsuperscript{*}\quad
Xiao Zhou\textsuperscript{1,}\textsuperscript{*}
\\[0.8em]
\textsuperscript{1}Shanghai Jiao Tong University
\\[0.5em]
{\small \textsuperscript{*}Corresponding authors:
\nolinkurl{weidi@sjtu.edu.cn}, \nolinkurl{zhou_xiao@sjtu.edu.cn}}
}

\hypersetup{
  pdftitle={Beyond Spatial Smoothing: Aligning Transcriptomic Heterogeneity for Gene Expression Prediction from Histopathology},
  pdfauthor={Zhuoyan Ge, Sinuo Xu, Dexuan He, Weidi Xie, Xiao Zhou}
}

\begin{document}
\maketitle
\input{sec/0_abstract}
\input{sec/1_intro}

\input{sec/2_related_work}

\input{sec/3_method}

\input{sec/4_experiments}

\input{sec/5_conclusion}
\input{sec/llm_usage}

{\small
  \bibliographystyle{ieeenat_fullname}
  \bibliography{main}
}

\input{sec/X_suppl}

\end{document}

%% file: preamble.tex
\relax

%% file: sec/0_abstract.tex
\begin{abstract}

Predicting spatial gene expression from histopathology offers an accessible alternative to spatial transcriptomics, yet preserving transcriptomic heterogeneity remains challenging. Recent methods combine pathology foundation model (PFM) features with contextual modeling to improve expression prediction. However, pretrained features may underrepresent transcriptomic differences between spots, while aggregation of overlapping neighborhood context can further weaken these differences. We introduce FRECKLE, which integrates regionally pooled patch tokens with global CLS embeddings from a frozen PFM to capture fine-grained morphology. Before global contextual aggregation, a KL-divergence objective aligns inter-spot feature similarity distributions with targets derived from measured expression correlations, encouraging transcriptionally meaningful representations. Distance-aware global attention and a regression head then predict the spatial gene expression. Experiments on ST-Net, HER2ST, and SCC demonstrate state-of-the-art gene expression prediction and improved preservation of inter-spot transcriptomic heterogeneity. Experiments across multiple PFMs further support the applicability of FRECKLE beyond a single encoder. Our code is available at \url{https://github.com/MAGIC-AI4Med/FRECKLE}.

\end{abstract}

%% file: sec/1_intro.tex
\section{Introduction}
\label{sec:intro}

\begin{figure*}[t]
\centering
\includegraphics[width=\textwidth]{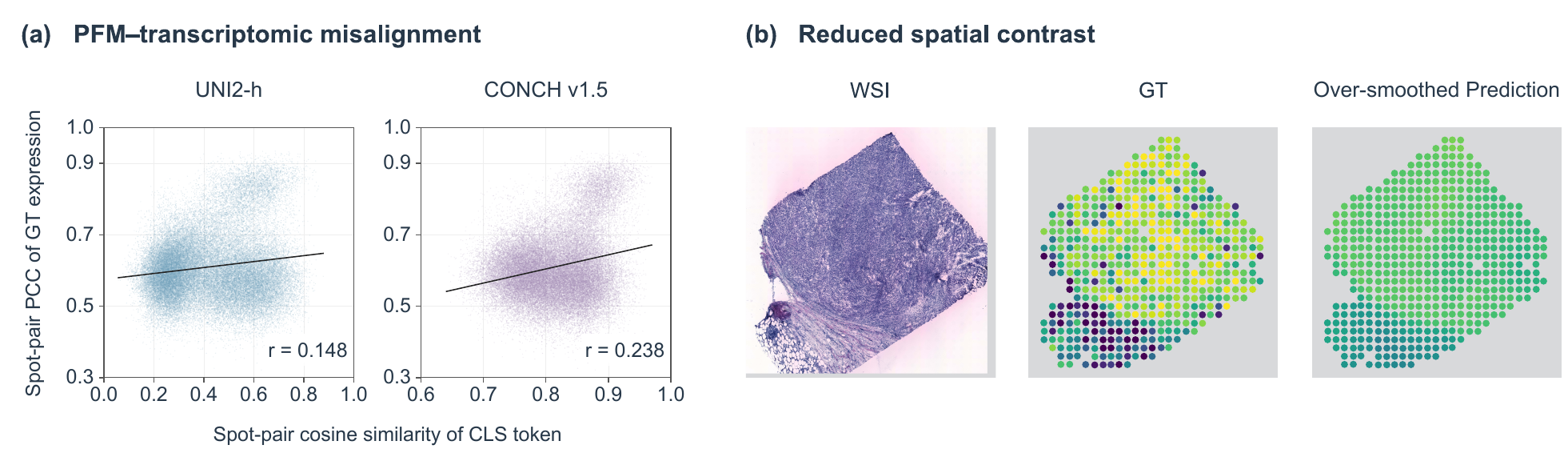}
\caption{\textbf{Motivation for preserving inter-spot heterogeneity.} (a) Pairwise cosine similarity of raw UNI2-h and CONCH v1.5 CLS embeddings versus Pearson correlation of measured gene-expression profiles. (b) Tissue image, ground-truth expression, and a contextual model prediction, illustrating differences in spatial contrast.}
\label{fig:motivation}
\end{figure*}

Spatial transcriptomics (ST) maps gene expression to tissue locations, revealing molecular heterogeneity within tissues and tumor microenvironments~\cite{rao2021spatial}. Resolving this heterogeneity helps delineate tumor boundaries, identify distinct tumor subregions, and characterize localized immune responses. However, the cost of ST profiling limits its widespread use, motivating the prediction of spatial gene expression from routinely acquired hematoxylin and eosin (H\&E) histology images~\cite{he2020stnet}.

Existing approaches have progressed from independent patch regression to increasingly comprehensive contextual modeling. Early methods, including ST-Net~\cite{he2020stnet} and DeepSpaCE~\cite{monjo2022efficient}, used convolutional networks to predict expression from individual spot-centered image patches without explicitly modeling inter-spot interactions. The development of pathology foundation models (PFMs), such as UNI~\cite{chen2024uni} and CONCH~\cite{lu2024conch}, subsequently provided transferable tile-level representations for downstream prediction. This enabled a feature-based paradigm in which pretrained tile embeddings serve as inputs to expression regressors, exemplified by the PFM evaluations in HEST-Benchmark~\cite{jaume2024hest}. 

Alongside advances in visual representation learning, contextual methods expanded prediction beyond individual tiles: TRIPLEX~\cite{chung2024triplex} integrates target, neighborhood, and whole-slide views, while MERGE~\cite{ganguly2025merge} propagates information through hierarchical graphs defined by spatial proximity and morphological similarity. More recent approaches explicitly combine PFM-derived features with contextual modeling. DeepSpot~\cite{nonchev2025deepspot} incorporates multi-level tissue context, and FEAST~\cite{jeong2026feast} combines local and global interactions through negative-aware attention and off-grid sampling. Despite differences in architecture, these contextual approaches share a central strategy: enriching each spot representation with evidence from other tissue locations. However, aggregating contextual information, particularly from overlapping local neighborhoods, could oversmooth predicted expression profiles and diminish transcriptomic heterogeneity between spots.

Preserving inter-spot transcriptomic heterogeneity faces challenges at both the representation and contextual aggregation stages. First, visual similarities inherited from pretrained PFMs are not necessarily aligned with transcriptomic relationships. Widely used PFMs such as UNI and CONCH are trained through visual self-supervision or image--text objectives, without explicitly aligning tile representations with measured spot expression profiles~\cite{chen2024uni,lu2024conch}. Their tile-level embeddings may therefore emphasize shared morphological characteristics while underrepresenting transcriptionally relevant differences. As shown in Fig.~1, this mismatch occurs across multiple PFMs: visual embeddings exhibit high pairwise cosine similarity even when the corresponding spot expression profiles have low Pearson correlation. Second, neighboring spots often share substantially overlapping contextual inputs. Aggregating this shared evidence can smooth predicted expression and weaken local contrasts, particularly across boundaries between transcriptionally distinct tissue regions. 

To address these challenges, we introduce FRECKLE, which combines fine-grained morphology with transcriptomic heterogeneity alignment. A frozen PFM extracts CLS and spatial patch tokens from each image tile. FRECKLE pools the patch tokens within spatial regions and integrates them with the CLS embedding to construct a spot representation that captures both global morphology and local detail. Before global attention, a KL-divergence loss aligns the distribution of pairwise feature similarities with a target distribution derived from spot-wise expression correlations. This supervision encourages spot representations to reflect transcriptomic heterogeneity before contextual aggregation. These representations then pass through distance-aware global attention and a regression head to predict gene expression. The model is trained jointly with heterogeneity alignment and expression MSE losses, requiring only H\&E images and spot coordinates at inference.

We evaluate FRECKLE on ST-Net~\cite{he2020stnet}, HER2ST~\cite{andersson2021her2st}, and SCC~\cite{ji2020scc}, following the benchmark protocol used by MERGE~\cite{ganguly2025merge} and FEAST~\cite{jeong2026feast}. Beyond expression prediction accuracy, we assess the preservation of transcriptomic heterogeneity by comparing spot-spot expression correlations between predictions and ground truth, complemented by gene-gene correlation analysis to evaluate the recovery of co-expression structure. Additional experiments across PFMs examine the applicability of our approach beyond a single encoder. FRECKLE achieves state-of-the-art expression prediction performance among the evaluated methods while more faithfully recovering inter-spot transcriptomic heterogeneity.

Our main contributions are summarized as follows:
\begin{enumerate}
    \item We introduce FRECKLE, a framework that integrates global CLS embeddings with region-aware patch-token features to construct fine-grained spot representations for spatial gene expression prediction.
    \item Motivated by mismatches between visual and transcriptomic relationships across PFMs, we develop a transcriptome-guided relational objective that aligns inter-spot feature similarities with expression-derived heterogeneity targets.
    \item FRECKLE achieves state-of-the-art expression prediction performance among the evaluated methods on three ST benchmarks and demonstrates improved preservation of inter-spot heterogeneity through spot-spot relational analysis.
\end{enumerate}

%% file: sec/2_related_work.tex
\section{Related Work}
\label{sec:related}

\paragraph{Spatial Expression Prediction before PFMs.}
ST-Net~\cite{he2020stnet} and DeepSpaCE~\cite{monjo2022efficient} established spot-level expression prediction using convolutional networks. Subsequent methods incorporated spatial dependencies: HisToGene~\cite{pang2021histogene} introduced spatial Transformer modeling, while Hist2ST~\cite{zeng2022hist2st} and THItoGene~\cite{jia2024thitogene} combined morphological feature extraction with Transformer and graph-based interactions. TRIPLEX~\cite{chung2024triplex} integrated target, neighborhood, and whole-slide views, and MERGE~\cite{ganguly2025merge} modeled spatial and morphological relationships through hierarchical graphs. Complementing these contextual approaches, BLEEP~\cite{xie2023bleep} learned a joint image--expression embedding space for reference-based prediction, using within-modality similarities to construct soft targets for cross-modal contrastive learning. Together, these studies established the importance of local morphology, contextual interactions, and molecular supervision for expression prediction.

\vspace{-5pt}
\paragraph{PFM Representations and Contextual Modeling.}
Pathology foundation models (PFMs), including UNI~\cite{chen2024uni}, CONCH~\cite{lu2024conch}, Virchow~\cite{vorontsov2024virchow}, Virchow2~\cite{zimmermann2024virchow2}, and KEEP~\cite{zhou2026keep}, provide transferable histology representations. HEST-Benchmark~\cite{jaume2024hest} evaluates a range of pretrained encoders for spatial expression prediction. Building on such representations, DeepSpot~\cite{nonchev2025deepspot} aggregates features from sub-spots and surrounding tissue through a DeepSets architecture. FmH2ST~\cite{wang2025fmh2st} combines a PFM branch with a separately learned fine-grained spot branch, incorporating spatial/feature graphs and collaborative branch supervision. FOCST~\cite{huang2026focst} combines UNI with spatially informed expression encoding and cross-modal contrastive learning, using within-modality similarities to construct soft alignment targets. FEAST~\cite{jeong2026feast} uses frozen UNI2-h representations and extends contextual interactions through fully connected, negative-aware attention and off-grid sampling. These methods explore complementary ways to adapt pretrained morphology through local detail, contextual modeling, and cross-modal supervision. However, contextual aggregation, particularly over overlapping neighborhoods, can oversmooth predicted expression profiles and weaken inter-spot transcriptional heterogeneity. 

\vspace{-5pt}

\paragraph{Spatial Heterogeneity Modeling.}
Recent methods address spatial heterogeneity through different modeling and supervision strategies. HEXST~\cite{byeon2026hexst} combines hexagonal shifted-window attention with gene-wise deviation matching to preserve spatial expression variation, while aligning spot features with scFoundation-derived transcriptomic embeddings. HiFusion~\cite{weng2026hifusion} captures intra-spot morphological heterogeneity through multiresolution sub-patch modeling and cross-scale feature alignment, and incorporates regional context through cross-attention. PSSD~\cite{zhang2026pssd} uses progressive spatial-semantic decoupling within conditional flow matching to balance spatial continuity and functional heterogeneity. FRECKLE focuses specifically on inter-spot relational supervision: it aligns pre-context feature similarity distributions with targets derived directly from correlations between measured expression profiles. We further use representational similarity analysis (RSA)~\cite{kriegeskorte2008rsa} to quantify the preservation of these transcriptomic relationships in learned representations and predicted expression.

%% file: sec/3_method.tex
\section{Method}
\label{sec:method}

\begin{figure*}[t]
\centering

\includegraphics[width=\textwidth]{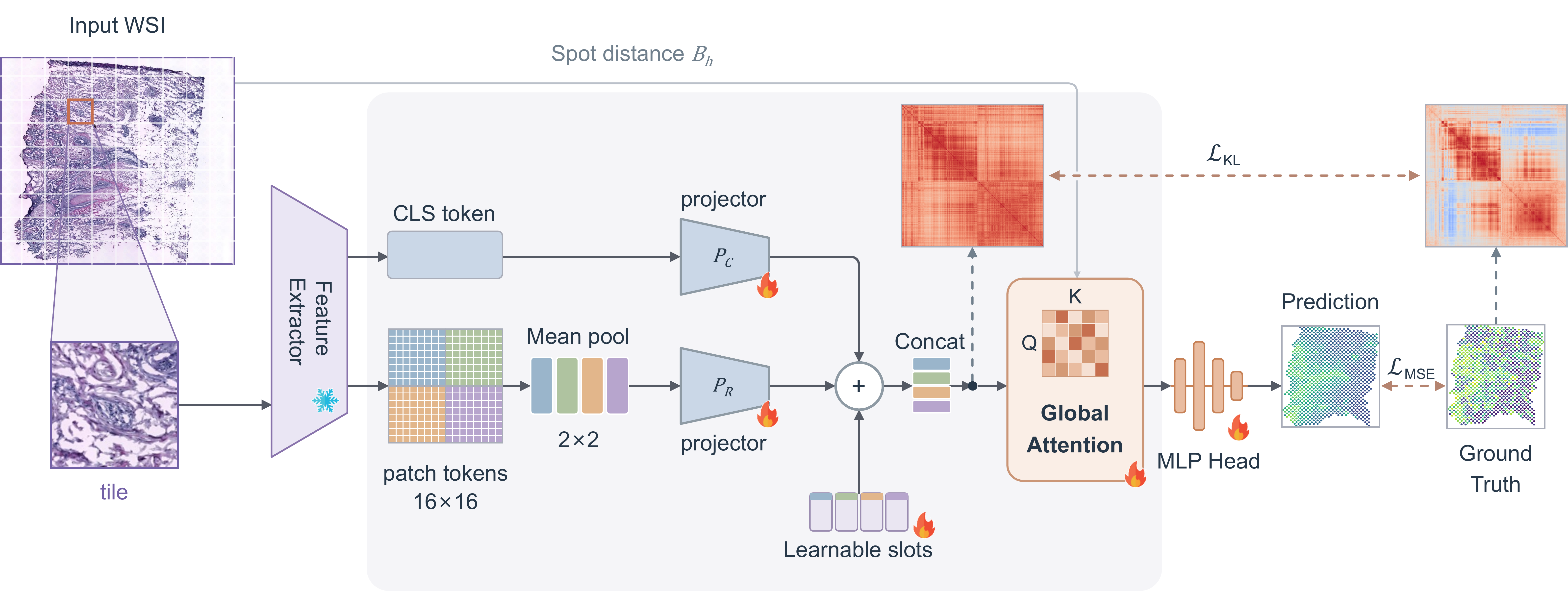}

\caption{\textbf{Overview of FRECKLE.} A frozen tile-level visual encoder provides CLS and spatial patch tokens. Quadrant pooling, content projections, and learnable slots form a spot representation, which is then processed by the global-attention block and a gene-expression head. Training uses transcriptomic heterogeneity alignment between the pre-context image representation and the ground truth expression.}
\label{fig:architecture}
\end{figure*}

FRECKLE addresses two challenges in histology-based expression prediction: pretrained visual representations may underrepresent molecular differences between spots, and contextual aggregation can further weaken these distinctions. To better preserve inter-spot transcriptomic heterogeneity, FRECKLE integrates global CLS embeddings with regional patch-token features and supervises their pairwise relationships using target expression profiles before contextual aggregation. These molecularly informed representations are then processed by distance-aware global attention and a regression head, enabling expression prediction to benefit from both spot-specific morphology and slide-wide context. Fig.~\ref{fig:architecture} provides an overview of the framework.

\subsection{Problem Formulation}
\label{sec:problem_formulation}

Let $\mathbf{I}$ denote an H\&E whole-slide image containing $N$ measured spots. For each spot $i$, let $\mathbf{x}_i$ denote its corresponding image tile, $\mathbf{p}_i\in\mathbb{R}^{2}$ its spatial coordinate, and $\mathbf{y}_i\in\mathbb{R}^{G}$ its target expression vector over $G$ genes. We denote the coordinates and expression profiles of all spots by $\mathbf{P}\in\mathbb{R}^{N\times2}$ and $\mathbf{Y}\in\mathbb{R}^{N\times G}$, respectively.

Our objective is to learn a model
\begin{equation}
\hat{\mathbf{Y}}=f_{\theta}(\mathbf{I},\mathbf{P})
\end{equation}
that accurately predicts gene expression at each spot while recovering inter-spot transcriptomic heterogeneity. Beyond individual expression values, we seek to preserve the pairwise expression relationships that characterize molecular similarities and differences between tissue locations. 

\subsection{Fine-grained Morphological Representation}
\label{sec:method_region}

A frozen pathology foundation model extracts a global CLS embedding
$\mathbf{c}_i\in\mathbb{R}^{D}$ and a spatial token grid $\mathbf{T}_i\in\mathbb{R}^{H_t\times W_t\times D}$ from each spot-centered image tile.
Here, $D$ denotes the encoder feature dimension, and $H_t$ and $W_t$ denote the spatial dimensions of the token grid.

To retain local morphological information, we partition the token grid into an $M\times M$ arrangement of non-overlapping regions $\{\mathcal{R}_q\}_{q=1}^{M^2}$, indexed in row-major order.
Averaging the tokens within each region yields a regional descriptor:
\begin{equation}
\mathbf{r}_{i,q}
=
\frac{1}{|\mathcal{R}_q|}
\sum_{t\in\mathcal{R}_q}\mathbf{T}_{i,t},
\qquad q\in\{1,\ldots,M^2\}.
\label{eq:region_pool}
\end{equation}

Let $d$ denote the dimension of the final spot representation, with $d$ divisible by $M^2$.
Two learnable linear projections $P_C,P_R:\mathbb{R}^{D}\rightarrow\mathbb{R}^{d/M^2}$
reduce the CLS embedding and regional descriptors to the same dimensionality for element-wise addition.
For each region, we combine the projected features with  a learnable region embedding 
$\mathbf{e}_q\in\mathbb{R}^{d/M^2}$:
\begin{equation}
\mathbf{z}_{i,q}
=
P_C(\mathbf{c}_i)
+
P_R(\mathbf{r}_{i,q})
+
\mathbf{e}_q.
\label{eq:region_fusion}
\end{equation}
The projection $P_R$ is shared across regions, and each $\mathbf{e}_q$ is shared across spots.
Concatenating the regional embeddings in row-major order yields the fine-grained spot representation:
\begin{equation}
\mathbf{h}_i
=
\operatorname{Concat}
\left(
\mathbf{z}_{i,1},
\ldots,
\mathbf{z}_{i,M^2}
\right)
\in\mathbb{R}^{d}.
\label{eq:precontext}
\end{equation}

\subsection{Transcriptomic Heterogeneity Alignment}
\label{sec:method_relation}
Pretrained visual features may underrepresent transcriptiomic differences between spots. We therefore align inter-spot feature relationships with those derived from target expression profiles to capture molecularly meaningful heterogeneity.
Following relational learning principles~\cite{passalis2018pkt,park2019rkd}, we formulate this alignment as matching anchor-wise similarity distributions before global contextual aggregation.
For distinct spots $i$ and $j$ within the same slide, we compute their expression similarity
using Pearson correlation across the $G$ target genes:
\begin{equation}
s^Y_{ij}
=
\frac{
\sum_{g=1}^{G}
(y_{ig}-\bar{y}_i)(y_{jg}-\bar{y}_j)
}{
\sqrt{\sum_{g=1}^{G}(y_{ig}-\bar{y}_i)^2}
\sqrt{\sum_{g=1}^{G}(y_{jg}-\bar{y}_j)^2}
},
\label{eq:expression_similarity}
\end{equation}
where $y_{ig}$ denotes the expression of gene $g$ at spot $i$, and $\bar{y}_i=\frac{1}{G}\sum_{g=1}^{G}y_{ig}$ is the mean expression across the target genes at that spot.
The corresponding visual similarity is computed using cosine similarity:
\begin{equation}
s^H_{ij}
=
\frac{
\langle\mathbf{h}_i,\mathbf{h}_j\rangle
}{
\|\mathbf{h}_i\|_2\|\mathbf{h}_j\|_2
}.
\label{eq:feature_similarity}
\end{equation}

For each anchor spot $i$, we convert its similarities to the other spots into probability distributions using row-wise softmax with temperature $\tau$:
\begin{equation}
\begin{aligned}
P^Y_{ij}
=
\frac{\exp(s^Y_{ij}/\tau)}
{\sum_{k\neq i}\exp(s^Y_{ik}/\tau)},\
P^H_{ij}
=
\frac{\exp(s^H_{ij}/\tau)}
{\sum_{k\neq i}\exp(s^H_{ik}/\tau)},
\ j\neq i.
\end{aligned}
\label{eq:relation_softmax}
\end{equation}
Self-pairs are masked before softmax, and relationships are computed only within each slide. 

We compute the KL divergence from the transcriptomic target distribution to the visual distribution for each anchor and average it over all spots in each slide:
\begin{equation}
\mathcal{L}_{\mathrm{rel}}
=
\frac{1}{N}
\sum_{i=1}^{N}
\sum_{j\neq i}
P^Y_{ij}
\log
\frac{P^Y_{ij}}{P^H_{ij}}.
\label{eq:rel_loss}
\end{equation}

This objective encourages spot representations to preserve the similarities and differences observed in target expression profiles.
The relational loss is applied to $\mathbf{h}_i$ before global contextual aggregation, with restricted gradient updates described in Section~\ref{sec:method_optimization}.

\subsection{Global Attention and Expression Prediction}
\label{sec:method_global}

Let $\mathbf{H}\in\mathbb{R}^{N\times d}$ collect the pre-context representations of all spots on a slide.
A global self-attention block integrates slide-wide context without restricting interactions to a fixed neighborhood graph.
Spatial proximity is incorporated through a fixed, head-specific distance bias, following ALiBi~\cite{press2022alibi} and its spatial adaptations in TITAN~\cite{ding2025titan}
and FEAST~\cite{jeong2026feast}.
For attention head $a$, the bias between spots $i$ and $j$ is \begin{equation}
B^{(a)}_{ij}
=
m_a\|\mathbf{p}_i-\mathbf{p}_j\|_2,
\qquad m_a<0,
\label{eq:spatial_bias}
\end{equation}
where $\mathbf{p}_i$ denotes the spatial coordinate of spot $i$ and $m_a$ is a fixed slope. Larger slope magnitudes impose stronger distance penalties, while smaller magnitudes allow
broader spatial interactions.

The block uses $A$ attention heads, each with dimension $d_a=d/A$. For each head, query, key, and value matrices $\mathbf{Q}^{(a)}$, $\mathbf{K}^{(a)}$, and $\mathbf{V}^{(a)}$ are obtained through learned linear projections of $\mathbf{H}$.
The spatial bias is added to the scaled dot-product logits:
\begin{equation}
\begin{aligned}
\mathbf{A}^{(a)}
&=
\operatorname{softmax}_{j}
\left(
\frac{\mathbf{Q}^{(a)}(\mathbf{K}^{(a)})^\top}
{\sqrt{d_a}}
+
\mathbf{B}^{(a)}
\right),\\
\mathbf{O}^{(a)}
&=
\mathbf{A}^{(a)}\mathbf{V}^{(a)}.
\end{aligned}
\label{eq:global_attention}
\end{equation}
The row-wise softmax normalizes attention over spots.
The head outputs are concatenated and linearly projected to obtain $\mathbf{O}\in\mathbb{R}^{N\times d}$.
This formulation permits slide-wide interactions while favoring spatially nearby spots.

The attention output is further processed through residual connections, layer normalization, and a feed-forward network to obtain contextualized spot representations $\mathbf{H}^{\mathrm{ctx}}\in\mathbb{R}^{N\times d}$.
A shared MLP then maps each representation $\mathbf{h}^{\mathrm{ctx}}_i$ to a predicted expression profile $\hat{\mathbf{y}}_i\in\mathbb{R}^{G}$.
Expression regression is supervised by mean squared error:
\begin{equation}
\mathcal{L}_{\mathrm{MSE}}
=
\frac{1}{NG}
\sum_{i=1}^{N}
\|\hat{\mathbf{y}}_i-\mathbf{y}_i\|_2^2.
\label{eq:reg_loss}
\end{equation}

\subsection{Training Objective and Optimization}
\label{sec:method_optimization}

We train FRECKLE using expression regression and auxiliary
transcriptomic heterogeneity alignment, both based on the same
target expression matrix $\mathbf{Y}$.
The PFM remains frozen throughout training.
Regression supervises all trainable parameters, while auxiliary
relational gradients are restricted to
$\theta_r=\{W_C,W_R\}$, the weight matrices of $P_C$ and $P_R$.

To prioritize expression prediction, we jointly process the
gradients over $\theta_r$ using an asymmetric projection inspired
by PCGrad~\cite{yu2020pcgrad}.
We remove only the relational gradient component opposing the
original MSE gradient, then cap the projected auxiliary norm at
the corresponding MSE-gradient norm.
Before global gradient clipping, the combined gradient is
\begin{equation}
\mathbf{g}_{\theta_r}
=
\nabla_{\theta_r}\mathcal{L}_{\mathrm{MSE}}
+
\lambda_t\widetilde{\mathbf{g}}_{\mathrm{rel}},
\label{eq:combined_gradient}
\end{equation}
where $\widetilde{\mathbf{g}}_{\mathrm{rel}}$ is the relational
gradient after joint conflict projection and norm limiting.
The weight $\lambda_t$ increases linearly from 0 to $\lambda_\text{max}$ over
the first 50 complete training passes and remains constant
thereafter.
All other trainable parameters receive only direct MSE loss
gradients.
Finally, we clip the full-model gradient to a maximum norm of 1
and perform one Adam update.

%% file: sec/4_experiments.tex
\providecommand{\baselinegroup}[1]{}
\renewcommand{\baselinegroup}[1]{%
  \multicolumn{10}{@{}l@{}}{%
    \setlength{\fboxsep}{0pt}%
    \makebox[0pt][l]{%
      \colorbox{black!7}{%
        \makebox[\textwidth][c]{%
          \strut\normalfont\itshape #1%
        }%
      }%
    }%
    \strut
  }%
}

\begin{table*}[t]
\centering
\footnotesize
\caption{Gene expression prediction on ST-Net, HER2ST,
and SCC. The eight conventional baseline rows use
published scores reported by FEAST~\cite{jeong2026feast},
with earlier results inherited from
MERGE~\cite{ganguly2025merge}.
HEXST and HiFusion are our
benchmark-adapted reproductions.
PCC denotes gene-wise PCC. Bold and underline indicate
the best and second-best entries in each column,
respectively.}
\label{tab:benchmark}
\begin{tabular*}{\textwidth}{@{\extracolsep{\fill}}lrrrrrrrrr@{}}
\toprule
& \multicolumn{3}{c}{ST-Net} & \multicolumn{3}{c}{HER2ST} & \multicolumn{3}{c}{SCC} \\
\cmidrule(lr){2-4}\cmidrule(lr){5-7}\cmidrule(lr){8-10}
Method & MSE$\downarrow$ & MAE$\downarrow$ & PCC$\uparrow$
       & MSE$\downarrow$ & MAE$\downarrow$ & PCC$\uparrow$
       & MSE$\downarrow$ & MAE$\downarrow$ & PCC$\uparrow$ \\
\midrule
ResNet+FCN & 0.1999 & 0.3448 & 0.5221 & 0.6623 & 0.6385 & 0.4629 & 0.6103 & 0.6290 & 0.4619 \\
BLEEP~\cite{xie2023bleep} & 0.3756 & 0.4736 & 0.0784 & 0.7426 & 0.6591 & 0.2747 & 0.6079 & 0.6013 & 0.4176 \\
HisToGene~\cite{pang2021histogene} & 0.3054 & 0.4336 & 0.1211 & 0.9452 & 0.7739 & 0.2062 & \textbf{0.3095} & \textbf{0.4367} & 0.1225 \\
Hist2ST~\cite{zeng2022hist2st} & 0.3811 & 0.4822 & 0.1525 & 0.7843 & 0.7286 & 0.2479 & 1.0190 & 0.7639 & 0.3003 \\
THItoGene~\cite{jia2024thitogene} & 0.2925 & 0.4111 & 0.3666 & 0.8436 & 0.7069 & 0.3445 & 0.6798 & 0.6442 & 0.3897 \\
TRIPLEX~\cite{chung2024triplex} & 0.1472 & 0.2943 & 0.2320 & 0.8982 & 0.6946 & 0.3927 & 0.4891 & 0.5356 & 0.5416 \\
MERGE~\cite{ganguly2025merge} & 0.1347 & 0.2834 & 0.6795 & 0.6422 & 0.6255 & 0.5037 & 0.5353 & 0.5838 & 0.5512 \\
FEAST~\cite{jeong2026feast} & \underline{0.1177} & \underline{0.2639} & \underline{0.7155} & \underline{0.5761} & \underline{0.5782} & \underline{0.5524} & 0.4501 & 0.5239 & \underline{0.5811} \\

\midrule
\baselinegroup{Heterogeneity-guided Approaches} \\

HEXST~\cite{byeon2026hexst}
& 0.1778 & 0.3273 & 0.5824
& 0.6037 & 0.6000 & 0.5338
& 0.4720 & 0.5297 & 0.5673 \\

HiFusion~\cite{weng2026hifusion}
& 0.1539 & 0.3015 & 0.6334
& 0.6223 & 0.6135 & 0.5092
& 0.5159 & 0.5602 & 0.4999 \\

\midrule
FRECKLE (Ours) & \textbf{0.1120} & \textbf{0.2573} & \textbf{0.7305} & \textbf{0.5669} & \textbf{0.5763} & \textbf{0.5677} & \underline{0.4410} & \underline{0.5140} & \textbf{0.5954} \\
 
\bottomrule
\end{tabular*}
\end{table*}

\section{Experiments}
\label{sec:experiments}

We evaluate FRECKLE on ST-Net, HER2ST, and SCC to assess expression prediction accuracy, preservation of transcriptomic heterogeneity, and applicability across PFMs.
Ablation studies examine the contributions of regional morphological features and relational supervision.

\vspace{-3pt}
\paragraph{Datasets and Preprocessing.}
ST-Net~\cite{he2020stnet} and HER2ST~\cite{andersson2021her2st} contain 68 breast cancer sections from 23 patients and 36 sections from 8 patients, respectively.
SCC~\cite{ji2020scc} comprises 12 cutaneous squamous cell carcinoma sections from 4 patients.
We follow the eight-fold slide-level protocol used by MERGE~\cite{ganguly2025merge} and FEAST~\cite{jeong2026feast}, retaining the original measured spots and the established
250-gene panel and gene order for each dataset.
Both regression and relational supervision use the provided SPCS-processed expression profiles~\cite{liu2022spcs}.

For the main UNI2-h experiments, we extract $256\times256$-pixel tiles at nominal $20\times$
magnification and resize them to $224\times224$ pixels.
For other PFMs, we extract features following each model’s input and preprocessing requirements. Details of the feature extraction procedure, encoder-specific image windows, and spot inclusion criteria are provided in the Supplementary Materials.

\vspace{-3pt}
\paragraph{Evaluation Metrics.}
Following MERGE~\cite{ganguly2025merge} and FEAST~\cite{jeong2026feast}, we evaluate expression
prediction accuracy using MSE, MAE, and PCC. Within each fold, MSE and MAE are computed over all
held-out spot-gene entries. PCC averages gene-wise Pearson correlations, each computed across the
concatenated held-out spots.
We also use representational similarity analysis
(RSA)~\cite{kriegeskorte2008rsa} to assess correspondence with transcriptomic
relations at the representation and prediction levels.

First, we assess whether image embeddings preserve inter-spot heterogeneity reflected in measured expression:
\begin{equation}
\mathrm{RSA}_{\mathrm{emb}}
=
\rho(\mathbf{s}_{H}, \mathbf{s}_{Y}),
\label{eq:exp_rsa_emb}
\end{equation}
where $\rho$ denotes Pearson correlation.
For each slide, $\mathbf{s}_{H}$ contains spot-pair cosine similarities between pre-context image embeddings, and $\mathbf{s}_{Y}$ contains the corresponding Pearson correlations between measured spot-wise expression profiles.
This metric quantifies how well embedding relationships reflect transcriptional similarities and differences between spots.

We then evaluate whether predicted expression preserves inter-spot heterogeneity and gene co-expression structure:
\begin{equation}
\begin{aligned}
\mathrm{RSA}_{\mathrm{spot}}
&= \rho(\mathbf{s}_{\hat{Y}}, \mathbf{s}_{Y}),\\
\mathrm{RSA}_{\mathrm{gene}}
&= \rho(\mathbf{c}_{\hat{Y}}, \mathbf{c}_{Y}).
\end{aligned}
\label{eq:exp_rsa_prediction}
\end{equation}
Here, $\mathbf{s}_{\hat{Y}}$ contains spot-pair Pearson correlations between predicted expression profiles.
The vectors $\mathbf{c}_{Y}$ and $\mathbf{c}_{\hat{Y}}$ contain gene-pair Pearson correlations across spots for measured and predicted expression, respectively. To avoid undefined Pearson correlations, we exclude genes with zero variance across spots in either measured or predicted expression when computing
$\mathrm{RSA}_{\mathrm{gene}}$.
These two metrics assess the recovery of relationships between spots and between genes, respectively.
All RSA metrics are computed separately for each slide using identically ordered, unique off-diagonal pairs.

RSA scores are averaged equally across slides within each fold.
Dataset-level scores for all metrics are then averaged equally across the eight folds.
The main benchmark reports each dataset separately; ablation and cross-PFM analyses report Macro scores,
defined as the unweighted mean across the three datasets. For all results reported as Macro averages, we provide the
corresponding results for ST-Net, HER2ST, and SCC in the
Supplementary Material, including eight-fold means and sample
standard deviations. The Supplementary Material also includes
additional visualizations complementing those presented in
the main paper.

\vspace{-5pt}
\paragraph{Implementation Details.}
The main experiments use a frozen UNI2-h encoder.
We set the relational temperature to $\tau=0.1$ and linearly increase the relational weight to $0.05$
over the first 50 complete training passes.
Training runs for 1,500 complete passes, with one update per training slide in each pass, using
Adam~\cite{kingma2015adam}, an initial learning rate of $10^{-4}$, weight decay of $10^{-5}$, and
cosine annealing.
All runs use a single NVIDIA A100 80GB GPU.
Additional architecture and optimization details are provided in Supplementary Materials.
Following the FEAST protocol, we select the checkpoint with the lowest held-out MSE in each fold and report its corresponding metrics.

\subsection{Gene Expression Prediction Accuracy}
\label{subsec:prediction_accuracy}
We evaluate FRECKLE against ten baseline methods on ST-Net, HER2ST, and SCC. For ResNet+FCN, BLEEP~\cite{xie2023bleep}, HisToGene~\cite{pang2021histogene}, Hist2ST~\cite{zeng2022hist2st}, THItoGene~\cite{jia2024thitogene}, TRIPLEX~\cite{chung2024triplex}, MERGE~\cite{ganguly2025merge}, and FEAST~\cite{jeong2026feast}, we use published scores reported by FEAST, including earlier results from MERGE. We additionally compare with HEXST~\cite{byeon2026hexst} and HiFusion~\cite{weng2026hifusion}, which we reproduce under the adopted benchmark protocol. Following their original encoder configurations, HEXST uses UNI features, while HiFusion uses ResNet-18 for spot-level feature extraction and ResNet-10 for regional context encoding.

\begin{figure*}[t]
\centering
\includegraphics[width=\textwidth]{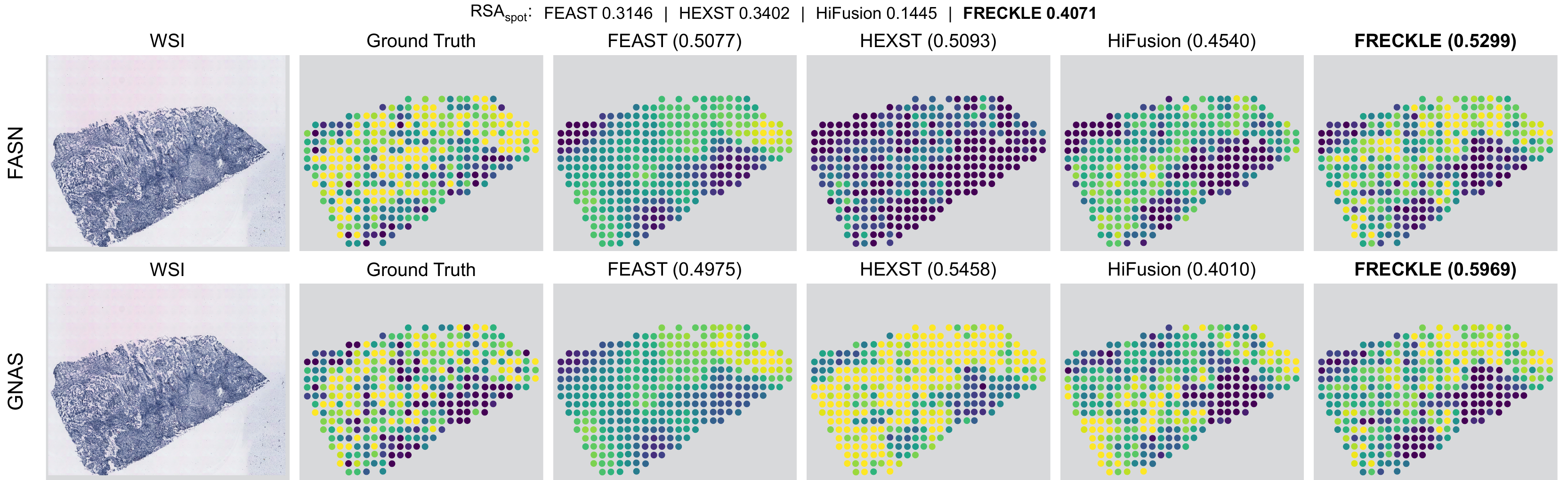}

\caption{
\textbf{Qualitative comparison of spatial expression
patterns for the cancer-relevant genes FASN and GNAS.}
We visualize a held-out ST-Net slide, showing the H\&E image,
SPCS-processed ground-truth expression, and predictions from FEAST, HEXST, HiFusion, and
FRECKLE.
Values in parentheses indicate gene-wise PCC between predicted and ground-truth
expression across 325 Original spots.
Prediction RSA$_{\mathrm{spot}}$ measures agreement between predicted and ground-truth inter-spot expression
relations using all 250 genes.
Within each gene, all expression maps share the same linear color scale, with values outside the
display range clipped to its endpoints.
}
\label{fig:expression_heatmaps}
\end{figure*}

As shown in Table~\ref{tab:benchmark}, FRECKLE achieves the highest gene-wise PCC on ST-Net, HER2ST, and SCC (0.7305, 0.5677, and 0.5954), exceeding the strongest baseline FEAST by 0.0150, 0.0153, and 0.0143, respectively. It also reduces MSE and MAE relative to FEAST across all datasets, ranking first in seven of nine dataset-metric comparisons and second in two. On SCC, HisToGene achieves lower MSE and MAE but substantially lower PCC.

Figure~\ref{fig:expression_heatmaps} compares FASN and GNAS expression on ST-Net slide BC24105\_C1. FRECKLE achieves the highest per-gene PCC for both genes (0.5299 and 0.5969) and retains more local expression variation than the smoother FEAST predictions while capturing the broad ground-truth patterns. It also achieves the highest slide-level $\mathrm{RSA}_{\mathrm{spot}}$ (0.4071), compared with HEXST (0.3402), FEAST (0.3146), and HiFusion (0.1445).

\subsection{Recovery of Transcriptomic Heterogeneity}
\label{subsec:heterogeneity}

We compare FRECKLE with FEAST, HEXST, and HiFusion using $\mathrm{RSA}_{\mathrm{spot}}$ and $\mathrm{RSA}_{\mathrm{gene}}$ to evaluate the preservation of inter-spot transcriptomic relationships and gene co-expression structure, respectively.

\begin{figure}[t]
\centering
\includegraphics[width=\columnwidth]{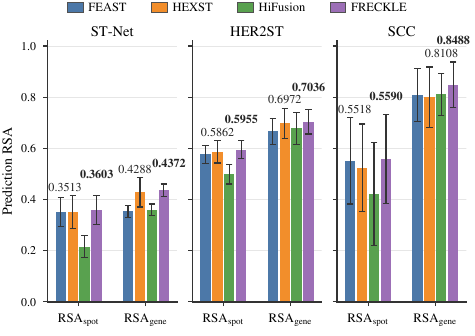}
\caption{Comparison of RSA$_{\mathrm{spot}}$ and
RSA$_{\mathrm{gene}}$ among FEAST, HEXST, HiFusion,
and FRECKLE on ST-Net, HER2ST, and SCC.
Bars represent eight-fold means, with sample
standard deviations shown as error bars.
Values above the bars indicate the corresponding
means, with bold highlighting the highest mean
for each dataset and metric.}
\label{fig:rsa_comparison}
\end{figure}

As shown in Figure~\ref{fig:rsa_comparison}, FRECKLE achieves the highest mean $\mathrm{RSA}_{\mathrm{spot}}$ on all three datasets: 0.3603 on ST-Net, 0.5955 on HER2ST, and 0.5590 on SCC. These exceed the strongest baseline means by 0.0090, 0.0093, and 0.0072, respectively, indicating improved preservation of transcriptomic heterogeneity as characterized by pairwise expression correlations, although performance varies across folds, particularly on SCC.

FRECKLE also achieves the highest mean $\mathrm{RSA}_{\mathrm{gene}}$, reaching 0.4372, 0.7036, and 0.8488 on ST-Net, HER2ST, and SCC, respectively. These results suggest improved recovery of gene co-expression structure.

\begin{table}[t]
\centering
\caption{Cross-PFM evaluation across four pathology foundation
models using equal-weighted three-dataset Macro means.
Bold indicates the best result within each PFM.
PCC denotes gene-wise PCC. RSA$_{\mathrm{gene}}$ uses
model-specific valid gene pairs.}
\label{tab:cross_pfm_macro}
\begingroup
\scriptsize
\setlength{\tabcolsep}{1.2pt}
\renewcommand{\arraystretch}{1.14}
\resizebox{\columnwidth}{!}{%
\begin{tabular}{@{}llcccccc@{}}
\toprule
PFM & Variant
& MSE$\downarrow$
& MAE$\downarrow$
& PCC$\uparrow$
& RSA$_{\mathrm{emb}}\uparrow$
& RSA$_{\mathrm{spot}}\uparrow$
& RSA$_{\mathrm{gene}}\uparrow$ \\
\midrule

UNI2-h & FEAST
& 0.3823 & 0.4573 & 0.6152
& 0.4065 & 0.4932 & 0.6096 \\
& HEXST
& 0.4270 & 0.4930 & 0.5460
& \textemdash & 0.4794 & 0.6321 \\
& FRECKLE
& \textbf{0.3733} & \textbf{0.4492}
& \textbf{0.6312} & \textbf{0.4839}
& \textbf{0.5049} & \textbf{0.6632} \\

\midrule

CONCH v1.5 & FEAST
& 0.3842 & 0.4577 & 0.6110
& 0.3956 & 0.4688 & 0.6047 \\
& HEXST
& 0.4203 & 0.4905 & 0.5559
& \textemdash & 0.4672 & 0.6379 \\
& FRECKLE
& \textbf{0.3770} & \textbf{0.4520}
& \textbf{0.6220} & \textbf{0.4809}
& \textbf{0.4927} & \textbf{0.6508} \\

\midrule

KEEP & FEAST
& 0.3797 & 0.4540 & 0.6145
& 0.3820 & 0.4753 & 0.6013 \\
& HEXST
& 0.4076 & 0.4799 & 0.5751
& \textemdash & 0.4798 & \textbf{0.6470} \\
& FRECKLE
& \textbf{0.3748} & \textbf{0.4516}
& \textbf{0.6228} & \textbf{0.4696}
& \textbf{0.4829} & 0.6396 \\

\midrule

Virchow & FEAST
& 0.3835 & 0.4582 & 0.6106
& 0.3317 & 0.4733 & 0.5977 \\
& HEXST
& 0.4262 & 0.4955 & 0.5447
& \textemdash & 0.4704 & 0.6398 \\
& FRECKLE
& \textbf{0.3759} & \textbf{0.4514}
& \textbf{0.6223} & \textbf{0.4582}
& \textbf{0.4865} & \textbf{0.6433} \\

\bottomrule
\end{tabular}%
}
\endgroup
\end{table}

\subsection{Cross-PFM Evaluation}
\label{subsec:cross_pfm_o2}

To assess whether FRECKLE's benefits extend across frozen pathology encoders, we evaluate four PFMs: UNI2-h, CONCH v1.5~\cite{ding2025titan}, KEEP~\cite{zhou2026keep}, and Virchow~\cite{vorontsov2024virchow}. For each PFM, we compare FRECKLE with reproduced FEAST~\cite{jeong2026feast} and HEXST~\cite{byeon2026hexst} models using features from the same encoder. HiFusion~\cite{weng2026hifusion} is excluded because it uses CNN-based image encoders rather than PFM-derived features. 

As shown in Table~\ref{tab:cross_pfm_macro}, FRECKLE achieves the lowest Macro MSE and MAE and the highest gene-wise PCC in all four PFM settings. Relative to FEAST, PCC improves by 0.0160 with UNI2-h, 0.0110 with CONCH v1.5, 0.0083 with KEEP, and 0.0117 with Virchow. These consistent gains indicate that the benefits of FRECKLE are not confined to its primary UNI2-h encoder.

FRECKLE also achieves the highest $\mathrm{RSA}_{\mathrm{spot}}$ in every setting, outperforming both FEAST and HEXST. Relative to FEAST, the largest improvement occurs with CONCH v1.5, from 0.4688 to 0.4927. Meanwhile, $\mathrm{RSA}_{\mathrm{emb}}$ improves across all four encoders, with the largest increase observed for Virchow (0.3317 to 0.4582). Together, these results support the applicability of transcriptomic heterogeneity across PFMs, although the larger gains in embedding alignment translate into more modest improvements in output relational fidelity. $\mathrm{RSA}_{\mathrm{emb}}$ is not reported for HEXST because a directly comparable pre-context representation has not been established.

FRECKLE outperforms FEAST in $\mathrm{RSA}_{\mathrm{gene}}$ across all four encoders and achieves the highest mean with UNI2-h, CONCH v1.5, and Virchow. These results suggest that heterogeneity alignment may also help preserve gene co-expression structure, although the benefits vary across encoders, with HEXST achieving a higher score on KEEP.

\subsection{Ablation Study}
\label{subsec:ablation}

We examine the contributions of regional patch-token
features and relational supervision, followed by sensitivity
analyses of the relational weight and spatial partition
resolution.

\begin{table}[t]
\centering
\small
\setlength{\tabcolsep}{3pt}
\caption{Ablation of regional patch-token features and
heterogeneity supervision with frozen UNI2-h.
Results are Macro averages across three datasets.}
\label{tab:ablation_macro}
\scalebox{0.74}{
\begin{tabular}{@{}cccccccc@{}}
\toprule
\shortstack{Patch\\tokens}
& \shortstack{Heterogeneity\\ Alignment}
& MSE$\downarrow$
& MAE$\downarrow$
& PCC$\uparrow$
& $\mathrm{RSA}_{\mathrm{emb}}\uparrow$
& $\mathrm{RSA}_{\mathrm{spot}}\uparrow$
& $\mathrm{RSA}_{\mathrm{gene}}\uparrow$ \\
\midrule
$\times$ & $\times$
& 0.3830 & 0.4567 & 0.6135
& 0.4445 & 0.4831 & 0.6584 \\

$\checkmark$ & $\times$
& \textbf{0.37330} & 0.44923 & 0.6300
& 0.4321 & 0.5041 & 0.6548 \\

$\checkmark$ & $\checkmark$
& 0.37333 & \textbf{0.44921} & \textbf{0.6312}
& \textbf{0.4839} & \textbf{0.5049} & \textbf{0.6632} \\
\bottomrule
\end{tabular}
}
\end{table}

\vspace{-3pt}
\paragraph{Contributions of Model Components.}
Table~\ref{tab:ablation_macro} shows that adding regional patch-token features improves Macro gene-wise PCC from 0.6135 to 0.6300 and $\mathrm{RSA}_{\mathrm{spot}}$ from 0.4831 to 0.5041, while reducing MSE and MAE. However, $\mathrm{RSA}_{\mathrm{emb}}$ and $\mathrm{RSA}_{\mathrm{gene}}$ decrease slightly, suggesting that richer morphology alone does not ensure better transcriptomic alignment. With regional features retained, heterogeneity alignment increases $\mathrm{RSA}_{\mathrm{emb}}$ from 0.4321 to 0.4839 and $\mathrm{RSA}_{\mathrm{gene}}$ from 0.6548 to 0.6632, with smaller gains in PCC and $\mathrm{RSA}_{\mathrm{spot}}$ and nearly unchanged prediction errors.

\begin{figure}[t]
\centering
\includegraphics[width=\columnwidth]{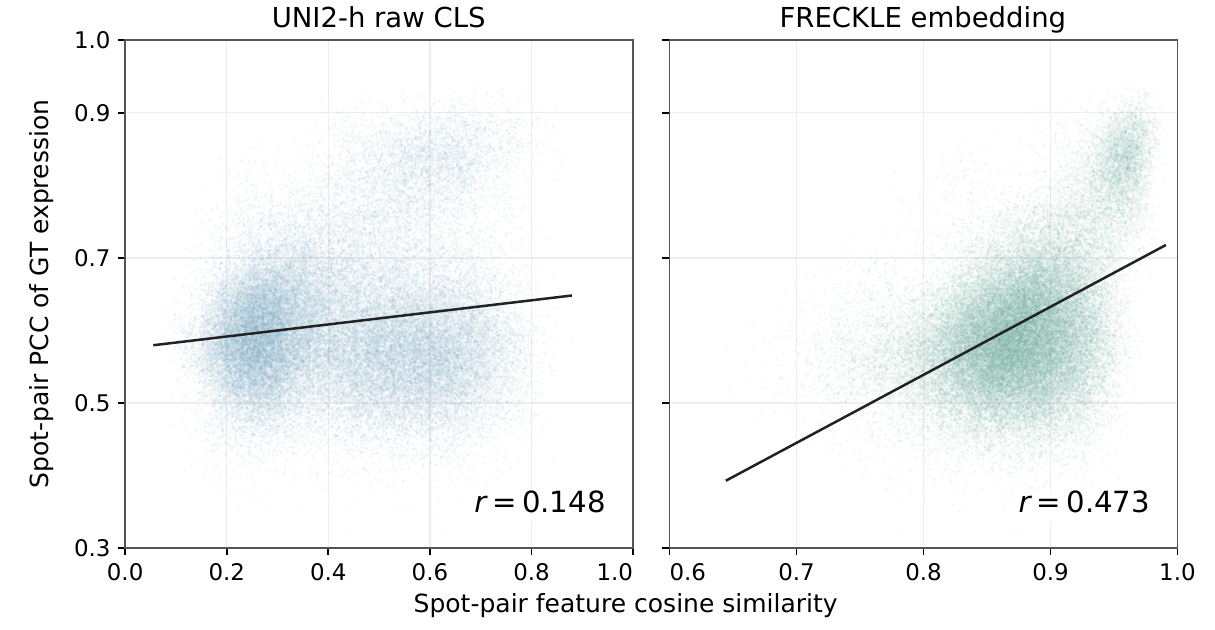}
\caption{\textbf{Recovering transcriptomic heterogeneity in image features.} 
Lines indicate linear fits; $r$ is Pearson correlation across within-slide spot pairs.}
\label{fig:embedding_heterogeneity}
\end{figure}

Figure~\ref{fig:embedding_heterogeneity} further illustrates the representation-level effect of the full method on a held-out slide from ST-Net. Compared with raw UNI2-h CLS embeddings, FRECKLE's pre-context embeddings increase $\mathrm{RSA}_{\mathrm{emb}}$ from 0.148 to 0.473, indicating closer agreement with measured inter-spot transcriptomic relationships.

\vspace{-3pt}
\paragraph{Sensitivity to Regional Partitioning.}

\begin{table}[t]
\centering
\caption{Sensitivity to regional partitioning.
All variants use relational KL; values are three-dataset
Macro means. Bold denotes the best available result
in each metric.}
\label{tab:regional_partition}
\begingroup
\footnotesize
\setlength{\tabcolsep}{1pt}
\renewcommand{\arraystretch}{1.12}
\begin{tabular*}{\columnwidth}{@{\extracolsep{\fill}}lcccccc@{}}
\toprule
Partition & MSE$\downarrow$ & MAE$\downarrow$ &
PCC$\uparrow$ & $\mathrm{RSA}_{\rm emb}\uparrow$ &
$\mathrm{RSA}_{\rm spot}\uparrow$ &
$\mathrm{RSA}_{\rm gene}\uparrow$ \\
\midrule
CLS-only & 0.3819 & 0.4572 & 0.6169 &
\textbf{0.4965} & 0.4844 & 0.6485 \\
$1\times1$ & \textbf{0.3709} & \textbf{0.4467} &
0.6294 & 0.4790 & 0.5016 & 0.6538 \\
$2\times2$  & 0.3733 & 0.4492 &
\textbf{0.6312} & 0.4839 &
\textbf{0.5049} & \textbf{0.6632} \\
$4\times4$ & 0.3723 & 0.4485 &
0.6287 & 0.4740 & 0.4965 & 0.6491 \\
$8\times8$ & 0.3799 & 0.4571 & 0.6193 &
0.4542 & 0.4898 & 0.6400 \\
\bottomrule
\end{tabular*}
\endgroup
\end{table}

Table~\ref{tab:regional_partition} compares regional partition granularities. The $2\times2$ configuration achieves the highest Macro PCC (0.6312), $\mathrm{RSA}_{\mathrm{spot}}$ (0.5049), and $\mathrm{RSA}_{\mathrm{gene}}$ (0.6632), while $1\times1$ pooling yields the lowest MSE and MAE. Finer $4\times4$ and $8\times8$ partitions reduce PCC to 0.6287 and 0.6193 and weaken predicted spot-pair relationships, supporting $2\times2$ as the default for expression correlation and relational preservation.

\begin{table}[t]
\centering
\footnotesize
\setlength{\tabcolsep}{3pt}
\caption{Sensitivity to the relational weight
$\lambda_{\max}$. Results are Macro averages across
three datasets. Bold indicates the best value
in each column.}
\label{tab:lambda_macro}
\scalebox{0.99}{
\begin{tabular}{@{}cccccccc@{}}
\toprule
$\lambda_{\max}$
& MSE$\downarrow$
& MAE$\downarrow$
& PCC$\uparrow$
& $\mathrm{RSA}_{\mathrm{emb}}\uparrow$
& $\mathrm{RSA}_{\mathrm{spot}}\uparrow$
& $\mathrm{RSA}_{\mathrm{gene}}\uparrow$ \\
\midrule
0.01
& 0.3740 & 0.4511 & 0.6285
& 0.4411 & 0.5003 & 0.6523 \\

0.02
& \textbf{0.3721} & 0.4509 & 0.6297
& 0.4553 & 0.5000 & 0.6557 \\

0.05
& 0.3733 & \textbf{0.4492} & \textbf{0.6312}
& 0.4839 & \textbf{0.5049} & \textbf{0.6632} \\

0.10
& 0.3723 & 0.4512 & 0.6273
& 0.5015 & 0.5029 & 0.6548 \\

0.20
& 0.3735 & 0.4513 & 0.6259
& \textbf{0.5130} & 0.5005 & 0.6589 \\
\bottomrule
\end{tabular}
}
\end{table}

\vspace{-3pt}

\paragraph{Sensitivity to the Relational Weight.}
Table~\ref{tab:lambda_macro} shows that $\lambda_{\max}=0.05$ achieves the highest Macro gene-wise PCC, $\mathrm{RSA}_{\mathrm{spot}}$, and $\mathrm{RSA}_{\mathrm{gene}}$, together with the lowest MAE, while 0.02 yields the lowest MSE. Although $\mathrm{RSA}_{\mathrm{emb}}$ increases with the relational weight, PCC declines beyond 0.05, indicating that stronger feature alignment does not necessarily improve prediction.

%% file: sec/5_conclusion.tex
\section{Conclusion}
\label{sec:conclusion}

We introduced FRECKLE, which combines regional patch-token features with global CLS embeddings and aligns inter-spot feature relationships with measured transcriptomic relationships before contextual aggregation. Across three public datasets, FRECKLE achieves the highest gene-wise PCC among compared methods and improves inter-spot heterogeneity preservation. Ablations support the contributions of regional features and heterogeneity alignment, while cross-PFM evaluations demonstrate consistent gains across encoders. These findings highlight the value of transcriptome-guided representation learning for accurate and heterogeneity-preserving spatial gene expression prediction.

%% file: sec/llm_usage.tex
\section*{LLM Usage Statement}
We used OpenAI's ChatGPT to obtain reviewer-style
feedback on the manuscript and to assist with
writing, editing, and restructuring the text,
as well as reviewing related work and citations.
OpenAI Codex was used for code generation and
implementation, and to assist with experimental
execution, evaluation, and result analysis.
All AI-assisted content was reviewed and verified
by the authors, who take full responsibility
for the scientific claims, experimental results,
and all submitted content.

%% file: sec/X_suppl.tex
\clearpage
\microtypesetup{protrusion=true,expansion=true}
\setcounter{section}{0}
\setcounter{table}{0}
\setcounter{figure}{0}
\setcounter{equation}{0}
\renewcommand{\thesection}{\Alph{section}}
\renewcommand{\thetable}{S\arabic{table}}
\renewcommand{\thefigure}{S\arabic{figure}}
\renewcommand{\theequation}{S\arabic{equation}}

\renewcommand{\theHsection}{supp.\arabic{section}}
\renewcommand{\theHtable}{supp.\arabic{table}}
\renewcommand{\theHfigure}{supp.\arabic{figure}}
\renewcommand{\theHequation}{supp.\arabic{equation}}

\maketitlesupplementary
  
\newcommand{\rsaemb}{\ensuremath{\mathrm{RSA}_{\mathrm{emb}}}}
\newcommand{\rsaspot}{\ensuremath{\mathrm{RSA}_{\mathrm{spot}}}}
\newcommand{\rsagene}{\ensuremath{\mathrm{RSA}_{\mathrm{gene}}}}
\newcommand{\meanstd}[2]{\ensuremath{#1\,{\pm}\,#2}}

\noindent Sections~\ref{sec:supp_protocol}--\ref{sec:supp_metrics} provide protocol, implementation, and evaluation details complementing the main paper.
Section~\ref{sec:supp_results} expands the Macro results by dataset; Sections~\ref{sec:supp_visualizations} and~\ref{sec:supp_genes} provide additional visualizations and the complete target-gene panels.

\section{Benchmark Protocol}
\label{sec:supp_protocol}
\subsection{Shared benchmark setting}
We follow the MERGE~\cite{ganguly2025merge} and FEAST~\cite{jeong2026feast} benchmark with the frozen 250-gene targets for each dataset.
Table~\ref{tab:supp_datasets} summarizes the original measured-spot populations; encoder-specific exclusions are detailed in Section~\ref{sec:supp_extraction}.

\begin{table}[t]
\centering\small
\caption{Canonical measured-spot populations before encoder-specific image-window exclusions.}
\label{tab:supp_datasets}
\begin{tabular}{@{}lrrrr@{}}
\toprule
Dataset & Slides & Patients & Genes & Spots \\
\midrule
ST-Net~\cite{he2020stnet} & 68 & 23 & 250 & 30,627 \\
HER2ST~\cite{andersson2021her2st} & 36 & 8 & 250 & 13,620 \\
SCC~\cite{ji2020scc} & 12 & 4 & 250 & 8,671 \\
\bottomrule
\end{tabular}
\end{table}

\subsection{Splits and checkpoint selection}
\label{sec:supp_selection}
Following FEAST, we sort slide IDs and apply \texttt{KFold} with eight splits, \texttt{shuffle=True}, and seed 3927.
Training and held-out slides are disjoint within each fold, and each slide is held out once.
Table~\ref{tab:supp_splits} lists the slide counts.

FRECKLE is evaluated after every complete training pass.
We select the earliest checkpoint attaining the lowest pooled held-out MSE over all retained measured spots and 250 genes.
All runs complete the full training budget; the same held-out fold is used for checkpoint selection and reporting.
\input{tables/split_overview}

\subsection{Expression targets}
The released \texttt{counts\_spcs\_to\_8n} arrays contain SPCS-smoothed expression values min-max rescaled to the eight-neighbor reference scale.
We preserve the measured-spot identities and 250-gene order, load the targets as FP32, and apply no additional gene filtering or target normalization.
The same arrays supervise expression regression and relational alignment.
Section~\ref{sec:supp_genes} lists the gene panels.

\section{Implementation Details}
\label{sec:supp_implementation}
\subsection{Encoder inputs and valid spots}
\label{sec:supp_extraction}
Frozen encoders process RGB windows in evaluation mode, using channel means $(0.485,0.456,0.406)$ and standard deviations $(0.229,0.224,0.225)$.
Table~\ref{tab:supp_encoders} specifies source-image windows, resizing, and native feature dimensions; physical fields of view depend on slide resolution.
CLS and row-major patch tokens are taken from the backbone's final normalized output, excluding register tokens.
FRECKLE mean-pools patch tokens within four regions in FP32 and applies no additional feature normalization before projection.

Within each PFM, FEAST, HEXST, and FRECKLE use the same measured spots.
CONCH v1.5 uses a larger $512\times512$ source window than the other encoders ($224\times224$ or $256\times256$).
Its strict centered-crop rule excludes 6 ST-Net and 19 HER2ST spots whose windows cross image boundaries; the other three encoders retain all 52,918 measured spots.
\input{tables/encoder_extraction}

\subsection{Trainable architecture}
Table~\ref{tab:supp_architecture} specifies the layers implementing main-paper Sections~3.2 and~3.4.
For UNI2-h, the $16\times16$ patch grid is pooled into four $8\times8$ regions in top-left, top-right, bottom-left, bottom-right order.
Their 192-dimensional states form the 768-dimensional pre-context representation $h_0$.
The distance bias uses array-row and array-column coordinates parsed from spot barcodes, without normalization or rescaling.
Global attention retains self-pairs, and the gene head applies ReLU after its final linear layer.
\input{tables/architecture_details}

\subsection{Relational-gradient update}
\label{sec:supp_gradient}
The relational loss follows main-paper Section~3.3.
Let $g=\nabla_{\theta_r}\mathcal{L}_{\mathrm{MSE}}$ and $q=\nabla_{\theta_r}\mathcal{L}_{\mathrm{rel}}$ be joint gradients over the two projection weight matrices $\theta_r=\{W_C,W_R\}$.
For $\lambda_t>0$, when both squared norms exceed $10^{-24}$, we compute
\begin{equation}
q_{\mathrm{proj}}=
q-\frac{\min(\langle q,g\rangle,0)}{\|g\|_2^2}g,
\end{equation}
then cap the auxiliary norm before weighting:
\begin{equation}
\widetilde q=
\begin{cases}
q_{\mathrm{proj}}\min\!\left(1,\frac{\|g\|_2}{\|q_{\mathrm{proj}}\|_2}\right), & \|q_{\mathrm{proj}}\|_2>0,\\
0, & \text{otherwise}.
\end{cases}
\end{equation}
The combined gradient is $g+\lambda_t\widetilde q$ on $\theta_r$; all other parameters, including projection biases and region embeddings, receive only direct MSE gradients.
We then clip the full-model gradient to a maximum norm of one before the Adam step.

Joint inner products, norms, and the weighted auxiliary projection are computed in FP64; the auxiliary contribution is cast to FP32 before addition to $g$.
It is zero if either original squared norm is at most $10^{-24}$, and auxiliary computation is skipped when $\lambda_t=0$.
The protector rejects nonfinite original squared norms or inner products.
Target Pearson precomputation requires centered spectra with norm above $10^{-12}$; visual features must be finite with positive norm.

\subsection{Training settings}
Table~\ref{tab:supp_training} summarizes optimization.
A pass visits all $S$ training slides once in shuffled order, with one update per complete slide, giving $1{,}500S$ updates per run.
Adam's $\beta_2=2^{-1/(5S)}$ gives a five-pass second-moment half-life; its coupled L2 decay is applied after global gradient clipping.

With $u$ completed updates, the next update uses $\lambda(u)=0.05\min(1,u/(50S))$: zero initially and 0.05 from the first update of pass 51.
\texttt{CosineAnnealingLR} steps after each optimizer update and once after each pass's held-out evaluation, producing a 200-step cosine cycle with $T_{\max}=100$.
The experiments used Python 3.10.20 and PyTorch 2.7.1 with CUDA 11.8.
\input{tables/training_details}

\subsection{Baseline adaptations}
\label{sec:supp_baselines}
Table~\ref{tab:supp_baseline_provenance} summarizes result sources.
The eight conventional baseline rows in main-paper Table~1 use published FEAST scores, including earlier MERGE results.
Cross-PFM and relational analyses instead use our locally reproduced FEAST models.

For HEXST~\cite{byeon2026hexst}, we retain HexSwin, HexRoPE, global modeling, and auxiliary supervision, adapting both prediction and deviation heads to 250 genes.
The MSE weight changes from 0.001 to 1.0; Pearson, deviation-matching, and transcriptomic feature-alignment weights remain 1.0, 0.1, and 0.1.
The peak learning rate is $4\times10^{-4}$.
For slides exceeding the stage-2 token capacity, the window radius increases from 12 to 13 to retain all measured spots.
Main-paper Table~1 and Figure~4 use native UNI v1 CLS features; Table~2 uses the corresponding PFM features with adapted input projections.

For HiFusion~\cite{weng2026hifusion}, we retain the ResNet-18 spot encoder, ResNet-10 region encoder, hierarchical intra-spot modeling, cross-scale fusion, and original regression and feature-alignment objectives, with outputs adapted to 250 genes.
We use batch size 32, mixed-slide training, and a locally tuned initial learning rate of $10^{-4}$.
Strict centered crops require $256\times256$ spot windows and $512\times512$ region windows.
Excluding spots with out-of-bounds region windows leaves 30,621 ST-Net, 13,601 HER2ST, and 8,671 SCC spots.

Both baselines complete their official 50-epoch budget and use minimum held-out MSE for selection under the common eight-fold protocol.
Main-paper Figure~4 evaluates each method on its own valid spots.
The spatial expression comparisons in Section~\ref{sec:supp_additional_qualitative} use the intersection of the four methods' retained spots.
\input{tables/baseline_provenance}

\section{Evaluation Details}
\label{sec:supp_metrics}
\subsection{Prediction metrics}
Following main-paper Section~4, MSE, MAE, and gene-wise PCC are computed from predictions and targets pooled over each fold's retained held-out spots.
The evaluator uses CPU FP32 arrays and rejects nonfinite inputs.
If a gene's Pearson denominator evaluates to zero in FP32, its PCC is set to zero and remains in the average over all 250 genes.

\subsection{RSA implementation}
We use the RSA definitions in main-paper Eqs.~(13)--(14), computing identically ordered, unique off-diagonal pairs within each slide in FP64.
For FRECKLE, \rsaemb{} uses $h_0$ before global attention.
Zero-norm features or zero-centered-norm target spectra are excluded from \rsaemb{}; zero-centered-norm prediction or target spectra are excluded from \rsaspot{}.
Spot-pair RSA is undefined with fewer than three valid spots or a constant pair-correlation vector; the reason is recorded.
Nonfinite inputs are rejected.

For \rsagene{}, each model and slide uses genes that are nonconstant in both prediction and target.
Identically zero gene profiles are excluded, while individual zero-valued spots remain in the calculation.
No undefined \rsagene{} scores occurred in the evaluated records.

\subsection{Metric aggregation}
RSA scores are averaged equally over slides within each fold; prediction metrics use the pooled spots described above.
Dataset results are the mean and sample standard deviation of eight fold scores, with the standard deviation using divisor seven.
Macro scores average the three dataset means equally.
All aggregation uses unrounded values.
Fold standard deviations describe variation, not confidence intervals; overlapping training folds and spot pairs sharing a spot are not independent replicates.

\section{Dataset-Level Results}
\label{sec:supp_results}
Tables~\ref{tab:supp_cross_pfm_stnet}--\ref{tab:supp_lambda} expand main-paper Tables~2--5 into dataset-specific eight-fold means and sample standard deviations.
The default FRECKLE entries across these analyses reuse the same 24 selected checkpoints.

\subsection{Cross-PFM evaluation}
\input{tables/results_cross_pfm_stnet}
\input{tables/results_cross_pfm_her2st}
\input{tables/results_cross_pfm_scc}
Tables~\ref{tab:supp_cross_pfm_stnet}, \ref{tab:supp_cross_pfm_her2st}, and \ref{tab:supp_cross_pfm_scc} report ST-Net, HER2ST, and SCC results, respectively.
HEXST's \rsaemb{} is N/A because a directly comparable pre-context representation has not been established.
Across the 12 PFM--dataset combinations, FRECKLE achieves the lowest MSE and highest gene-wise PCC in all 12 cases, the lowest MAE in 11, the highest \rsaspot{} in 9, and the highest \rsagene{} in 7.

\subsection{Component ablation}
\input{tables/results_components}
Table~\ref{tab:supp_components} expands main-paper Table~3.
The CLS-only reference uses a two-layer front end; regional variants add pooled patch-token features and learnable region embeddings.
Regional features improve gene-wise PCC and \rsaspot{} on all three datasets.
Adding relational KL further improves \rsaemb{} and gene-wise PCC on all three, while the full model has the highest \rsagene{} on HER2ST and SCC.

\subsection{Regional partitioning}
\input{tables/results_partition}
Table~\ref{tab:supp_partition} expands main-paper Table~4; all five variants use relational KL.
CLS-only excludes patch tokens, whereas $1\times1$ pools the entire spatial grid.
For an $M\times M$ partition, the projection width per region is $768/M^2$.
The $1\times1$, $2\times2$, $4\times4$, and $8\times8$ models have 9,051,514, 7,280,890, 6,838,234, and 6,727,570 trainable parameters, respectively; CLS-only has 8,460,922.
The $4\times4$ variant gives the highest ST-Net gene-wise PCC (0.7335), while $2\times2$ gives the highest gene-wise PCC and \rsagene{} on HER2ST and SCC.
On HER2ST, $1\times1$ has slightly higher \rsaspot{} than $2\times2$.

\subsection{Relational weight}
\input{tables/results_lambda}
Table~\ref{tab:supp_lambda} expands main-paper Table~5, varying only $\lambda_{\max}$.
Across all three datasets, \rsaemb{} increases monotonically over the tested weights.
Gene-wise PCC peaks at 0.05 on HER2ST and SCC and at 0.02 on ST-Net (0.7326).
The 0.05 rows reuse the final FRECKLE checkpoints.

\subsection{Prediction RSA results}
Table~\ref{tab:supp_prediction_rsa} reports the means and sample standard deviations underlying main-paper Figure~4.
FRECKLE has the highest mean \rsaspot{} and \rsagene{} on all three datasets.
These results use each method's own valid spots, as specified in Section~\ref{sec:supp_baselines}.

\twocolumn[\input{tables/prediction_rsa}\par\medskip]
\raggedbottom

\section{Additional Visualizations}
\label{sec:supp_visualizations}
\subsection{Spatial expression maps}
\label{sec:supp_additional_qualitative}
Extending main-paper Figure~3, we show additional held-out slides for \textit{FASN} and \textit{GNAS} using the same visualization layout.
These selected examples combine higher per-gene PCC with higher \rsaspot{} for FRECKLE on shared measured spots, illustrating improved prediction accuracy and preservation of transcriptomic heterogeneity. Figure~\ref{fig:supp_extra_expression} presents the comparisons.

\begin{figure*}[p]
\centering
\makebox[\textwidth][l]{%
  \raisebox{0pt}[467.69876pt][0pt]{%
    \includegraphics[scale=1]{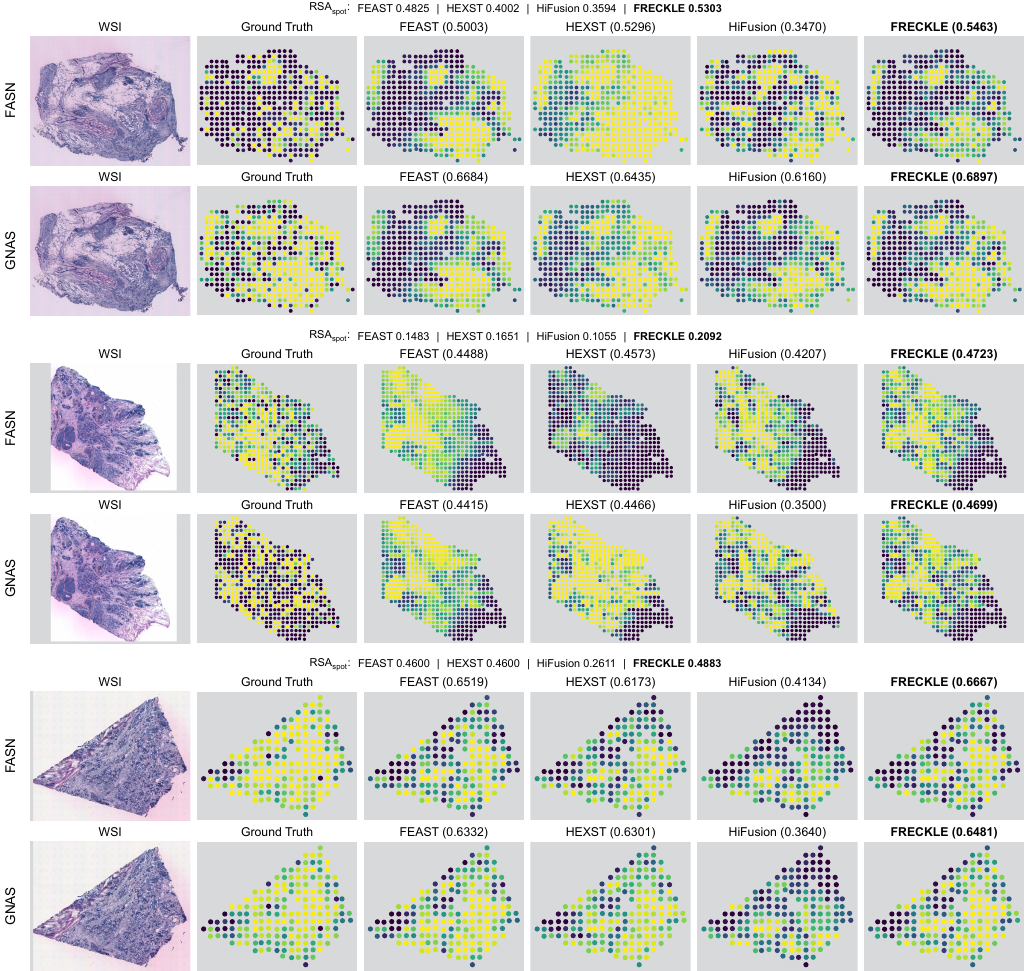}}%
}
\caption{\textbf{Additional qualitative comparisons of spatial expression for \textit{FASN} and \textit{GNAS}.} Selected held-out slides from ST-Net and HER2ST are visualized using the same two-row, six-column layout as Figure~3 of the main paper. For each slide, panels show the H\&E image, the SPCS-processed ground-truth expression, and predictions from FEAST, HEXST, HiFusion, and FRECKLE. Numbers in parentheses are per-slide gene-wise PCC values for the displayed gene, while the top line gives slide-level \rsaspot{} calculated over all 250 target genes. All four methods use the same measured-spot intersection for each slide. For each gene, the ground-truth and prediction panels share one display range, with linear normalization and a high-contrast viridis palette. Slides are selected because FRECKLE outperforms all three baselines in \rsaspot{} and in both gene-wise PCC values.}
\label{fig:supp_extra_expression}
\end{figure*}

\begin{figure*}[p]
\ContinuedFloat
\centering
\makebox[\textwidth][l]{%
  \raisebox{0pt}[625.567pt][0pt]{%
    \includegraphics[scale=1]{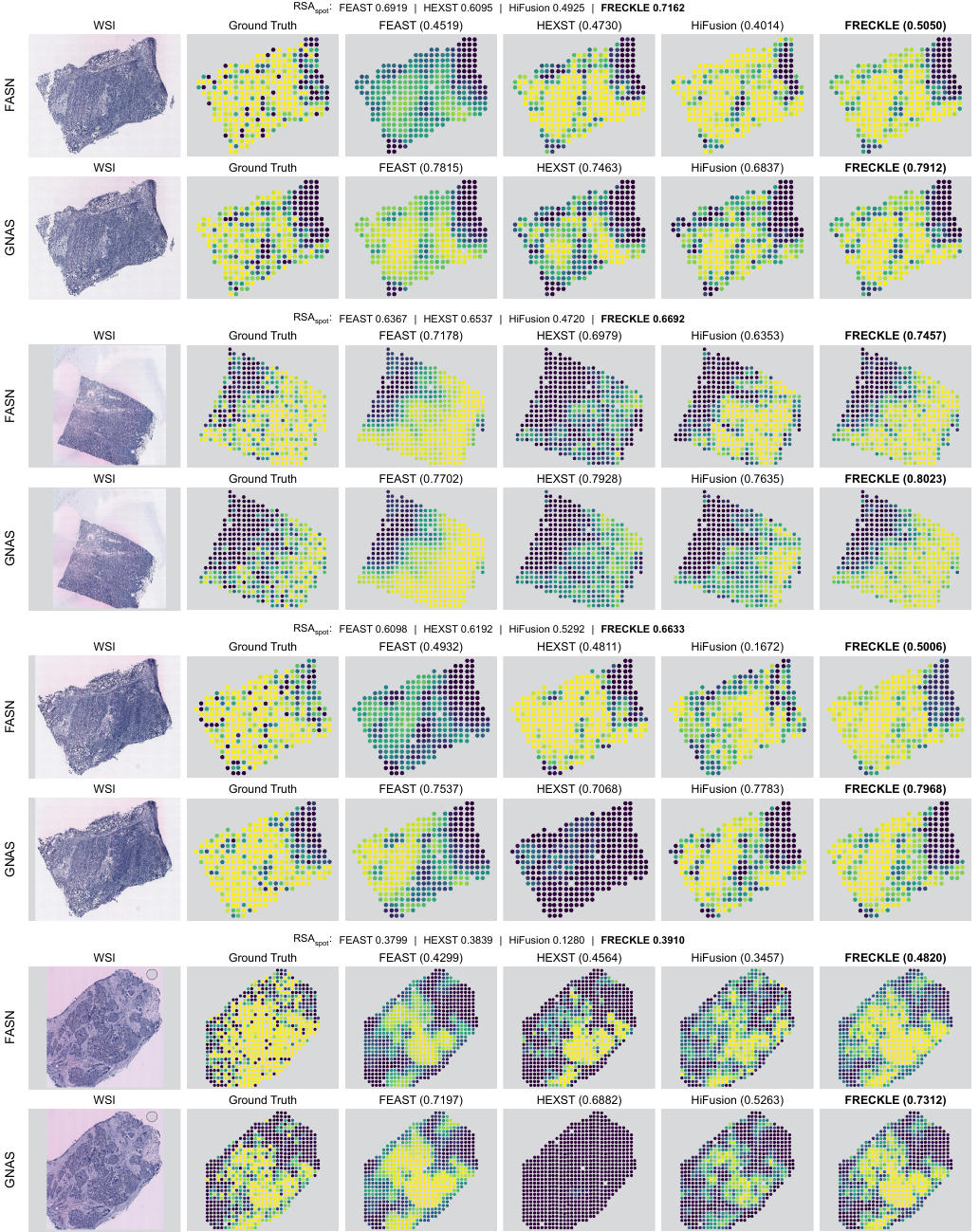}}%
}
\end{figure*}

\begin{figure*}[p]
\ContinuedFloat
\centering
\makebox[\textwidth][l]{%
  \raisebox{0pt}[467.69876pt][0pt]{%
    \includegraphics[scale=1]{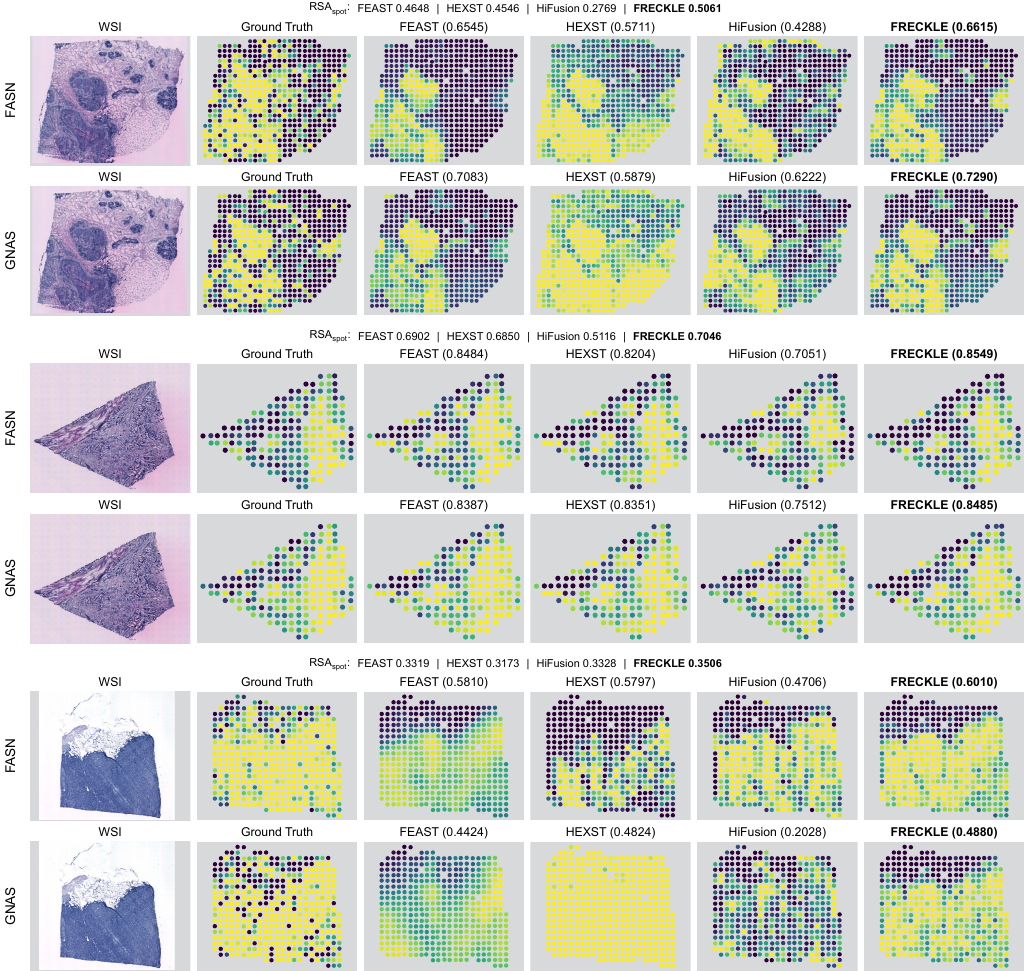}}%
}
\end{figure*}

\begin{figure*}[p]
\ContinuedFloat
\centering
\makebox[\textwidth][l]{%
  \raisebox{0pt}[309.83128pt][0pt]{%
    \includegraphics[scale=1]{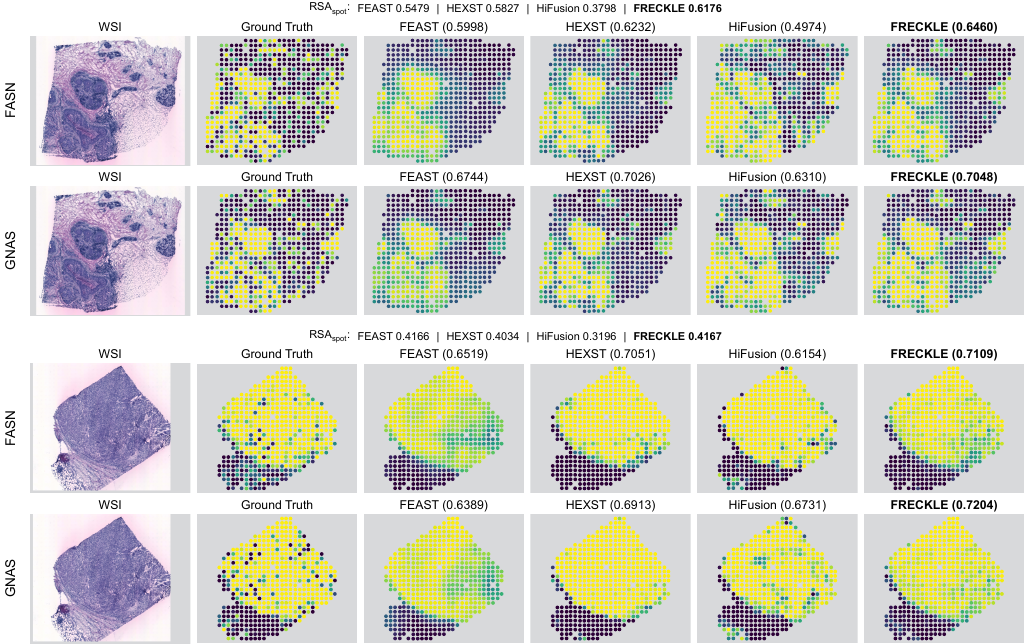}}%
}
\end{figure*}

\subsection{Cross-PFM feature alignment}
\label{sec:supp_cross_pfm_alignment}

Extending main-paper Figure~5, we compare raw CLS embeddings with FRECKLE's pre-context representations for UNI2-h, CONCH~v1.5, KEEP, and Virchow.
The selected slides show stronger correspondence between image-feature similarities and ground-truth inter-spot expression relationships across all four encoders, before global contextual aggregation. Figure~\ref{fig:supp_cross_pfm_alignment} shows these comparisons.

\begin{figure*}[p]
\centering
\makebox[\textwidth][l]{%
  \raisebox{0pt}[553.07333pt][0pt]{%
    \includegraphics[scale=1]{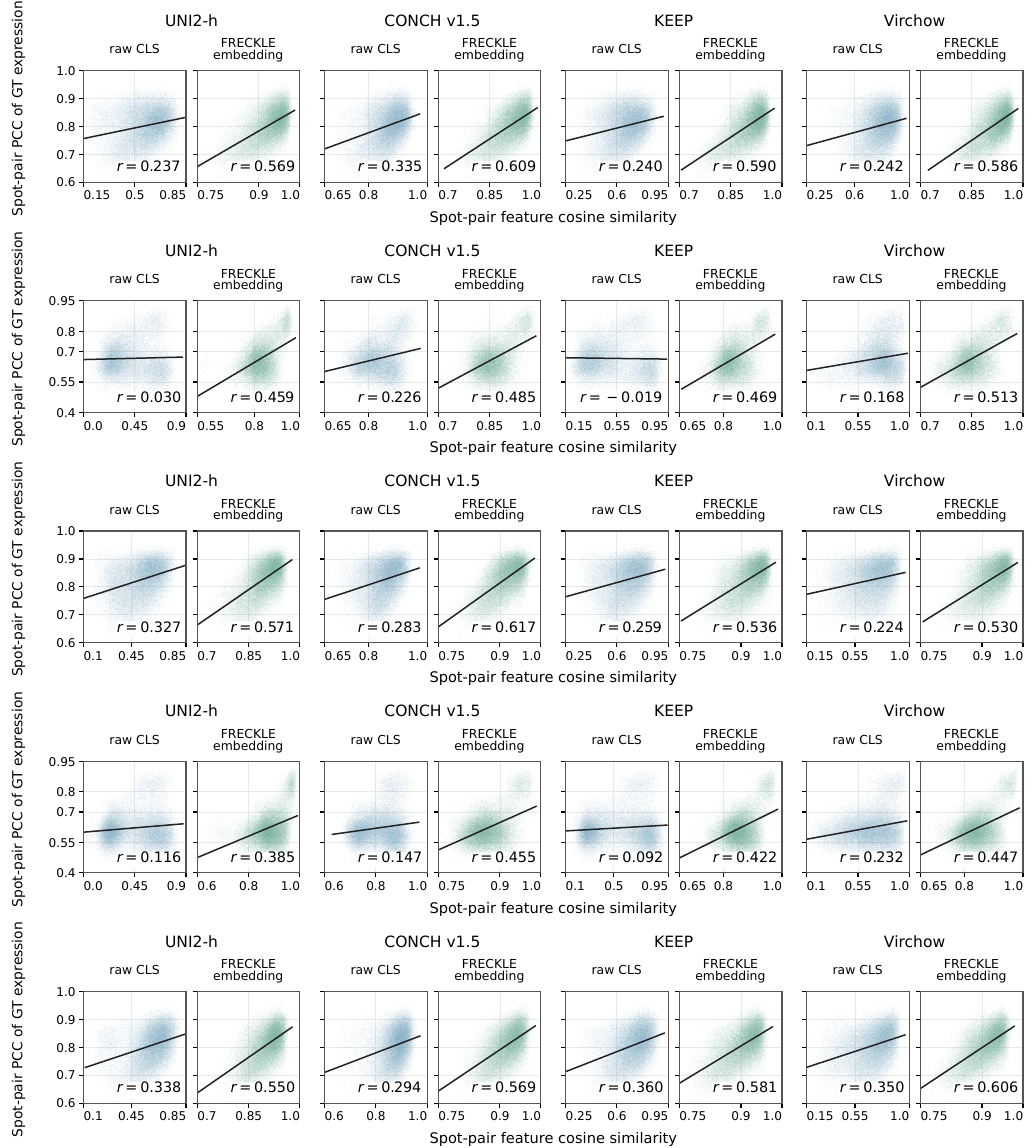}}%
}
\caption{\textbf{Cross-PFM visualization of embedding--transcriptome alignment on additional held-out slides.} For each slide, four pairs of scatter plots compare the raw CLS representation of UNI2-h, CONCH~v1.5, KEEP, and Virchow with the corresponding FRECKLE pre-context representation. Each point denotes an unordered pair of original measured spots, with feature cosine similarity on the horizontal axis and ground-truth spot-expression Pearson correlation on the vertical axis. The coefficient $r$ is computed over all valid spot pairs; scatter displays may be reproducibly subsampled for legibility. Within each slide, all panels share the same ground-truth spot-pair support and vertical scale, while horizontal ranges are adjusted to the feature-similarity distributions for display. Examples are selected to exhibit positive alignment gains across all four encoders.}
\label{fig:supp_cross_pfm_alignment}
\end{figure*}

\begin{figure*}[p]
\ContinuedFloat
\centering
\makebox[\textwidth][l]{%
  \raisebox{0pt}[553.07333pt][0pt]{%
    \includegraphics[scale=1]{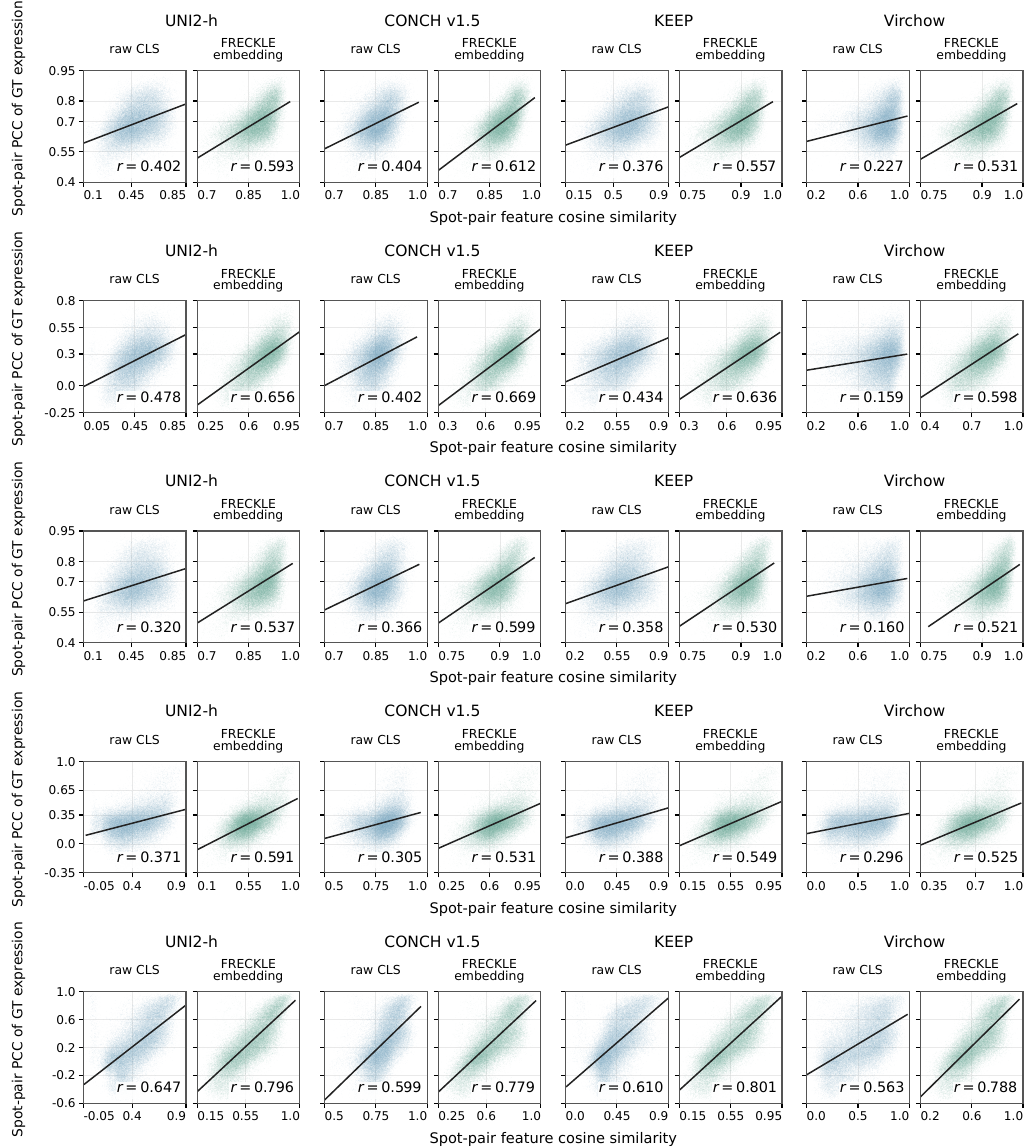}}%
}
\end{figure*}

\begin{figure*}[p]
\ContinuedFloat
\centering
\makebox[\textwidth][l]{%
  \raisebox{0pt}[553.07333pt][0pt]{%
    \includegraphics[scale=1]{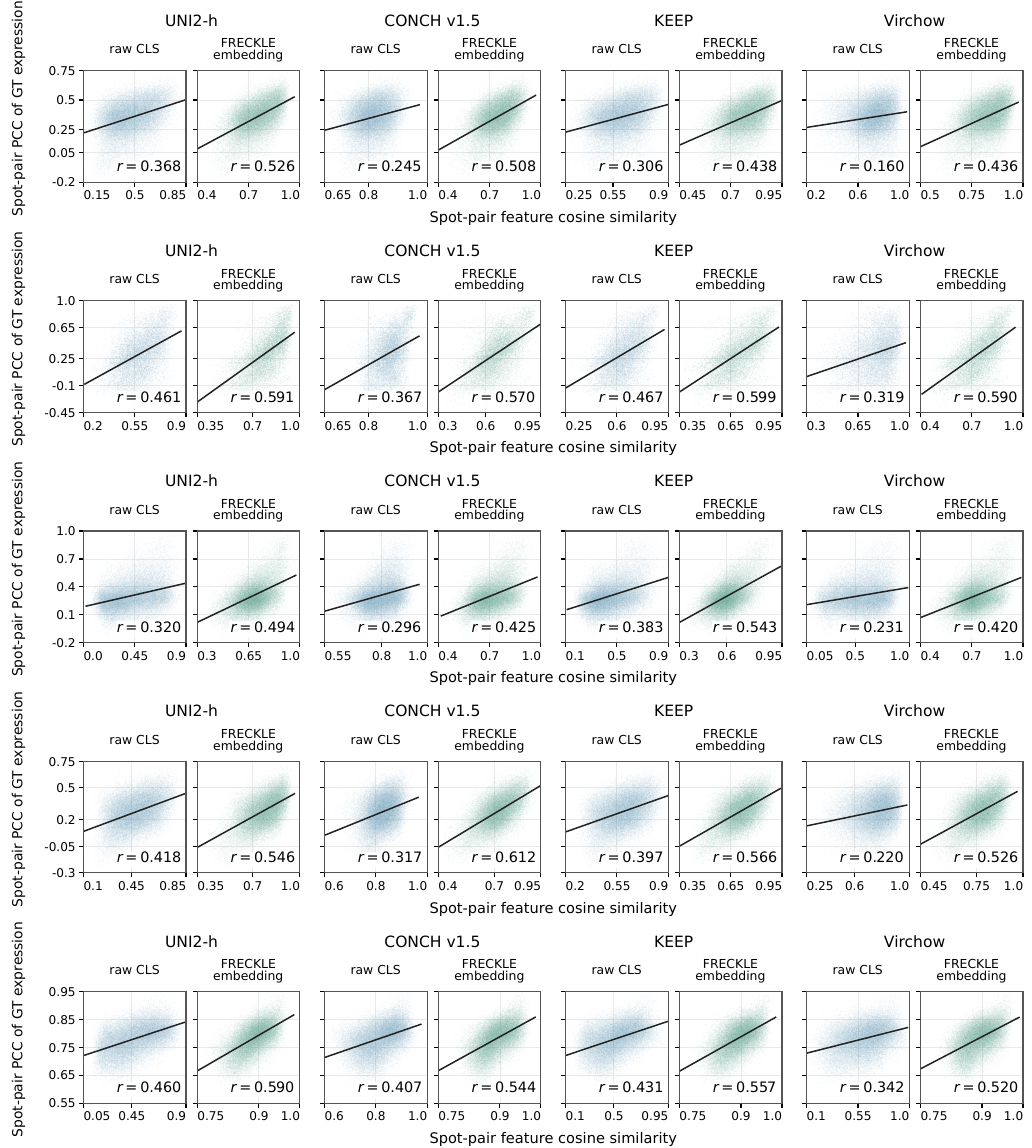}}%
}
\end{figure*}

\newpage

\section{Complete Target-Gene Panels}
\label{sec:supp_genes}
Following the 250-gene benchmark setting adopted by
MERGE~\cite{ganguly2025merge} and FEAST~\cite{jeong2026feast},
we predict 250 target genes for each of ST-Net, HER2ST, and SCC.
Tables~\ref{tab:genes_stnet}, \ref{tab:genes_her2st}, and
\ref{tab:genes_scc} list the target gene symbols in the exact
column order of the released processed expression arrays
used in our experiments. The same target matrices and gene
ordering are used in our locally reproduced FEAST comparisons.
\input{tables/genes_stnet}
\input{tables/genes_her2st}
\input{tables/genes_scc}

\clearpage

%% file: tables/split_overview.tex
\begin{table*}[t]
\centering\small
\caption{Training and held-out slide counts in the frozen eight-fold benchmark. The split is at the slide level.}
\label{tab:supp_splits}
\begin{tabular}{@{}lcccccc@{}}
\toprule
& \multicolumn{2}{c}{ST-Net} & \multicolumn{2}{c}{HER2ST} & \multicolumn{2}{c}{SCC} \\
\cmidrule(lr){2-3}\cmidrule(lr){4-5}\cmidrule(lr){6-7}
Fold & Train slides & Held-out slides & Train slides & Held-out slides & Train slides & Held-out slides \\
\midrule
0 & 59 & 9 & 31 & 5 & 10 & 2 \\
1 & 59 & 9 & 31 & 5 & 10 & 2 \\
2 & 59 & 9 & 31 & 5 & 10 & 2 \\
3 & 59 & 9 & 31 & 5 & 10 & 2 \\
4 & 60 & 8 & 32 & 4 & 11 & 1 \\
5 & 60 & 8 & 32 & 4 & 11 & 1 \\
6 & 60 & 8 & 32 & 4 & 11 & 1 \\
7 & 60 & 8 & 32 & 4 & 11 & 1 \\
\bottomrule
\end{tabular}
\end{table*}

%% file: tables/encoder_extraction.tex

\begin{table*}[t]
\centering
\small
\caption{Window, network input, and native spatial
features for the four frozen encoders.
Retained counts refer to original measured spots
across the three datasets, excluding pseudo-spots.}
\label{tab:supp_encoders}
\begin{tabular}{@{}lp{0.14\textwidth}p{0.19\textwidth}p{0.25\textwidth}p{0.22\textwidth}@{}}
\toprule
Encoder & Window & Input / resize
& Native feature width and grid
& Spot inclusion \\
\midrule

UNI2-h
& $256\times256$
& $224\times224$, bilinear
& 1,536, $16\times16$ grid, 8 registers excluded
& Shift inward if needed; 52,918 spots \\

CONCH v1.5
& $512\times512$
& $448\times448$, bilinear
& 1,024, $28\times28$ grid
& Strict centered crop; exclude out-of-bounds windows; 52,893 spots \\

KEEP
& $256\times256$
& $224\times224$, bicubic
& 1,024, $14\times14$ grid
& Shift inward if needed; 52,918 spots \\

Virchow
& $224\times224$
& $224\times224$, no resizing needed
& 1,280, $16\times16$ grid
& Strict centered crop; all 52,918 spots retained \\

\bottomrule
\end{tabular}
\end{table*}

%% file: tables/architecture_details.tex
\begin{table}[t]
\centering\small
\caption{Trainable architecture of FRECKLE with frozen UNI2-h features.}
\label{tab:supp_architecture}
\begin{tabular}{@{}p{0.49\columnwidth}p{0.43\columnwidth}@{}}
\toprule
Component & Configuration \\
\midrule
Primary encoder & Frozen UNI2-h \\
Default regions & $2\times2$ mean pooling \\
Representation dimension $d$ & 768 \\
CLS / regional projection & $1{,}536\rightarrow192$, with bias \\
Region embeddings & $4\times192$, $\mathcal{N}(0,0.02^2)$ \\
Global context & One full-slide block \\
Attention heads & 8 of width 96 \\
Spatial bias slope & $-2^{-a}$ for head $a$ \\
Normalization & Two post-LNs and a final LN, $\epsilon=10^{-5}$ \\
Attention projections & Q/K/V without bias, output with bias \\
Feed-forward network & $768\rightarrow1{,}152\rightarrow768$, GELU \\
Gene head & $768\rightarrow1{,}536\rightarrow768\rightarrow250$, ReLU \\
Dropout ($p=0.3$) & Attention probabilities, both FFN layers, both hidden head layers \\
Prediction dimension & 250 genes \\
Trainable parameter count & 7,280,890 \\
\bottomrule
\end{tabular}
\end{table}

%% file: tables/training_details.tex
\begin{table}[t]
\centering\small
\caption{Optimization settings for FRECKLE.}
\label{tab:supp_training}
\begin{tabular}{@{}p{0.49\columnwidth}p{0.43\columnwidth}@{}}
\toprule
Setting & Value \\
\midrule
Optimizer & Adam \\
Initial learning rate & $10^{-4}$ \\
Weight decay & $10^{-5}$ \\
Adam betas / epsilon & $(0.9,2^{-1/(5S)})$, $10^{-8}$ \\
Scheduler & \texttt{CosineAnnealingLR}, $T_{\max}=100$ \\
Scheduler clock / minimum LR & Slide update and pass end, $10^{-6}$ \\
Training length & 1,500 complete passes \\
Update unit & One training slide \\
Relational temperature & $\tau=0.1$ \\
Final auxiliary weight & $\lambda_{\max}=0.05$ \\
Ramp duration & First 50 passes \\
Auxiliary parameter scope & $W_C,W_R$ only \\
Global gradient norm cap & 1 \\
Checkpoint selection & Minimum held-out MSE \\
Seed / precision & 3927 / FP32 \\
Hardware per run & A100 80GB \\
\bottomrule
\end{tabular}
\end{table}

%% file: tables/baseline_provenance.tex
\begin{table*}[t]
\centering\small
\caption{Sources and settings of the baseline comparisons.}
\label{tab:supp_baseline_provenance}
\begin{tabular}{@{}p{0.24\textwidth}p{0.22\textwidth}p{0.24\textwidth}p{0.20\textwidth}@{}}
\toprule
Analysis / method & Result source & Encoder setting & Further record \\
\midrule
Table 1, conventional baselines & Published FEAST scores with earlier MERGE results & Published configurations & Dataset-level means from the literature \\

Table 1, HEXST
& Benchmark-adapted reproduction
& Native UNI v1 CLS
& Two 250-gene heads; MSE weight 1;
50 epochs \\

Table 1, HiFusion
& Benchmark-adapted reproduction
& ResNet-18 and ResNet-10
& Mixed-slide training; LR $10^{-4}$;
50 epochs \\

Table 2, FEAST and HEXST
& Selected local runs
& Four PFMs in Table~\ref{tab:supp_encoders}
& Matched measured spots within each PFM \\

Main-paper Figure 4, baselines
& Selected local checkpoints
& UNI2-h FEAST; native UNI v1 HEXST;
CNN-based HiFusion
& Method-specific valid spots;
fold metrics in Table~\ref{tab:supp_prediction_rsa} \\

\bottomrule
\end{tabular}
\end{table*}

%% file: tables/results_cross_pfm_stnet.tex
\begin{table*}[t]
\centering
\footnotesize
\setlength{\tabcolsep}{3.4pt}
\caption{Dataset-resolved cross-PFM evaluation on ST-Net, expanding main-paper Table~2. Values are eight-fold means $\pm$ sample standard deviations. The pre-context $\mathrm{RSA}_{\mathrm{emb}}$ is unavailable for HEXST. }
\label{tab:supp_cross_pfm_stnet}
\begin{tabular}{@{}llcccccc@{}}
\toprule
PFM & Model & MSE$\downarrow$ & MAE$\downarrow$ & PCC$\uparrow$ & $\mathrm{RSA}_{\mathrm{emb}}\uparrow$ & $\mathrm{RSA}_{\mathrm{spot}}\uparrow$ & $\mathrm{RSA}_{\mathrm{gene}}\uparrow$ \\
\midrule
 & FEAST & $0.1180 \pm 0.0150$ & $0.2640 \pm 0.0202$ & $0.7140 \pm 0.0356$ & $0.2902 \pm 0.0535$ & $0.3513 \pm 0.0566$ & $0.3537 \pm 0.0241$ \\
UNI2-h & HEXST & $0.1927 \pm 0.0489$ & $0.3410 \pm 0.0405$ & $0.5414 \pm 0.1168$ & N/A & $0.3454 \pm 0.0469$ & $0.4166 \pm 0.0589$ \\
 & FRECKLE & $\boldsymbol{0.1120} \pm 0.0131$ & $\boldsymbol{0.2573} \pm 0.0177$ & $\boldsymbol{0.7305} \pm 0.0319$ & $\boldsymbol{0.3639} \pm 0.0574$ & $\boldsymbol{0.3603} \pm 0.0566$ & $\boldsymbol{0.4372} \pm 0.0239$ \\
\midrule
 & FEAST & $0.1192 \pm 0.0146$ & $0.2660 \pm 0.0190$ & $0.7110 \pm 0.0363$ & $0.2902 \pm 0.0547$ & $0.3390 \pm 0.0574$ & $0.3506 \pm 0.0186$ \\
CONCH v1.5 & HEXST & $0.1730 \pm 0.0523$ & $0.3233 \pm 0.0472$ & $0.5849 \pm 0.0989$ & N/A & $0.3375 \pm 0.0899$ & $0.4194 \pm 0.0834$ \\
 & FRECKLE & $\boldsymbol{0.1125} \pm 0.0143$ & $\boldsymbol{0.2577} \pm 0.0189$ & $\boldsymbol{0.7281} \pm 0.0341$ & $\boldsymbol{0.3787} \pm 0.0581$ & $\boldsymbol{0.3517} \pm 0.0633$ & $\boldsymbol{0.4319} \pm 0.0141$ \\
\midrule
 & FEAST & $0.1192 \pm 0.0149$ & $0.2664 \pm 0.0201$ & $0.7117 \pm 0.0391$ & $0.2778 \pm 0.0515$ & $0.3403 \pm 0.0585$ & $0.3461 \pm 0.0334$ \\
KEEP & HEXST & $0.1582 \pm 0.0303$ & $0.3103 \pm 0.0273$ & $0.6237 \pm 0.0562$ & N/A & $\boldsymbol{0.3541} \pm 0.0630$ & $\boldsymbol{0.4496} \pm 0.0437$ \\
 & FRECKLE & $\boldsymbol{0.1136} \pm 0.0134$ & $\boldsymbol{0.2589} \pm 0.0198$ & $\boldsymbol{0.7252} \pm 0.0329$ & $\boldsymbol{0.3596} \pm 0.0573$ & $0.3418 \pm 0.0538$ & $0.4153 \pm 0.0269$ \\
\midrule
 & FEAST & $0.1225 \pm 0.0144$ & $0.2690 \pm 0.0196$ & $0.7046 \pm 0.0355$ & $0.2333 \pm 0.0453$ & $0.3312 \pm 0.0539$ & $0.3287 \pm 0.0216$ \\
Virchow & HEXST & $0.1853 \pm 0.0411$ & $0.3357 \pm 0.0353$ & $0.5503 \pm 0.1175$ & N/A & $0.3269 \pm 0.0484$ & $\boldsymbol{0.4177} \pm 0.0604$ \\
 & FRECKLE & $\boldsymbol{0.1148} \pm 0.0160$ & $\boldsymbol{0.2600} \pm 0.0219$ & $\boldsymbol{0.7236} \pm 0.0382$ & $\boldsymbol{0.3561} \pm 0.0572$ & $\boldsymbol{0.3403} \pm 0.0633$ & $0.4162 \pm 0.0172$ \\
\bottomrule
\end{tabular}
\end{table*}

%% file: tables/results_cross_pfm_her2st.tex
\begin{table*}[t]
\centering
\footnotesize
\setlength{\tabcolsep}{3.4pt}
\caption{Dataset-resolved cross-PFM evaluation on HER2ST, expanding main-paper Table~2. Values are eight-fold means $\pm$ sample standard deviations. The pre-context $\mathrm{RSA}_{\mathrm{emb}}$ is unavailable for HEXST. }
\label{tab:supp_cross_pfm_her2st}
\begin{tabular}{@{}llcccccc@{}}
\toprule
PFM & Model & MSE$\downarrow$ & MAE$\downarrow$ & PCC$\uparrow$ & $\mathrm{RSA}_{\mathrm{emb}}\uparrow$ & $\mathrm{RSA}_{\mathrm{spot}}\uparrow$ & $\mathrm{RSA}_{\mathrm{gene}}\uparrow$ \\
\midrule
 & FEAST & $0.5805 \pm 0.1263$ & $0.5853 \pm 0.0746$ & $0.5485 \pm 0.0610$ & $0.4856 \pm 0.0306$ & $0.5765 \pm 0.0357$ & $0.6661 \pm 0.0507$ \\
UNI2-h & HEXST & $0.6121 \pm 0.1492$ & $0.6022 \pm 0.0879$ & $0.5284 \pm 0.0548$ & N/A & $0.5762 \pm 0.0394$ & $0.6817 \pm 0.0723$ \\
 & FRECKLE & $\boldsymbol{0.5669} \pm 0.1207$ & $\boldsymbol{0.5763} \pm 0.0711$ & $\boldsymbol{0.5677} \pm 0.0627$ & $\boldsymbol{0.5602} \pm 0.0243$ & $\boldsymbol{0.5955} \pm 0.0339$ & $\boldsymbol{0.7036} \pm 0.0475$ \\
\midrule
 & FEAST & $0.5818 \pm 0.1183$ & $0.5843 \pm 0.0681$ & $0.5456 \pm 0.0634$ & $0.4619 \pm 0.0318$ & $0.5484 \pm 0.0430$ & $0.6570 \pm 0.0661$ \\
CONCH v1.5 & HEXST & $0.6041 \pm 0.1384$ & $0.5998 \pm 0.0793$ & $0.5270 \pm 0.0573$ & N/A & $0.5718 \pm 0.0425$ & $\boldsymbol{0.6974} \pm 0.0559$ \\
 & FRECKLE & $\boldsymbol{0.5703} \pm 0.1144$ & $\boldsymbol{0.5792} \pm 0.0677$ & $\boldsymbol{0.5581} \pm 0.0643$ & $\boldsymbol{0.5550} \pm 0.0388$ & $\boldsymbol{0.5808} \pm 0.0480$ & $0.6914 \pm 0.0612$ \\
\midrule
 & FEAST & $0.5746 \pm 0.1233$ & $\boldsymbol{0.5773} \pm 0.0703$ & $0.5531 \pm 0.0625$ & $0.4590 \pm 0.0290$ & $0.5675 \pm 0.0389$ & $0.6694 \pm 0.0611$ \\
KEEP & HEXST & $0.5911 \pm 0.1264$ & $0.5932 \pm 0.0717$ & $0.5392 \pm 0.0583$ & N/A & $\boldsymbol{0.5807} \pm 0.0312$ & $\boldsymbol{0.7019} \pm 0.0509$ \\
 & FRECKLE & $\boldsymbol{0.5699} \pm 0.1167$ & $0.5845 \pm 0.0759$ & $\boldsymbol{0.5591} \pm 0.0669$ & $\boldsymbol{0.5461} \pm 0.0253$ & $0.5780 \pm 0.0396$ & $0.6827 \pm 0.0585$ \\
\midrule
 & FEAST & $0.5785 \pm 0.1248$ & $0.5834 \pm 0.0736$ & $0.5483 \pm 0.0618$ & $0.3873 \pm 0.0332$ & $0.5687 \pm 0.0392$ & $0.6651 \pm 0.0565$ \\
Virchow & HEXST & $0.6066 \pm 0.1402$ & $0.5998 \pm 0.0771$ & $0.5326 \pm 0.0567$ & N/A & $\boldsymbol{0.5809} \pm 0.0440$ & $\boldsymbol{0.7055} \pm 0.0517$ \\
 & FRECKLE & $\boldsymbol{0.5716} \pm 0.1211$ & $\boldsymbol{0.5781} \pm 0.0712$ & $\boldsymbol{0.5548} \pm 0.0631$ & $\boldsymbol{0.5367} \pm 0.0296$ & $0.5782 \pm 0.0419$ & $0.6907 \pm 0.0605$ \\
\bottomrule
\end{tabular}
\end{table*}

%% file: tables/results_cross_pfm_scc.tex
\begin{table*}[t]
\centering
\footnotesize
\setlength{\tabcolsep}{3.4pt}
\caption{Dataset-resolved cross-PFM evaluation on SCC, expanding main-paper Table~2. Values are eight-fold means $\pm$ sample standard deviations. The pre-context $\mathrm{RSA}_{\mathrm{emb}}$ is unavailable for HEXST. }
\label{tab:supp_cross_pfm_scc}
\begin{tabular}{@{}llcccccc@{}}
\toprule
PFM & Model & MSE$\downarrow$ & MAE$\downarrow$ & PCC$\uparrow$ & $\mathrm{RSA}_{\mathrm{emb}}\uparrow$ & $\mathrm{RSA}_{\mathrm{spot}}\uparrow$ & $\mathrm{RSA}_{\mathrm{gene}}\uparrow$ \\
\midrule
 & FEAST & $0.4484 \pm 0.1345$ & $0.5226 \pm 0.1077$ & $0.5832 \pm 0.1013$ & $0.4436 \pm 0.1581$ & $0.5518 \pm 0.1691$ & $0.8089 \pm 0.1041$ \\
UNI2-h & HEXST & $0.4763 \pm 0.1441$ & $0.5356 \pm 0.1065$ & $0.5682 \pm 0.1050$ & N/A & $0.5167 \pm 0.1662$ & $0.7981 \pm 0.1157$ \\
 & FRECKLE & $\boldsymbol{0.4410} \pm 0.1309$ & $\boldsymbol{0.5140} \pm 0.1004$ & $\boldsymbol{0.5954} \pm 0.0977$ & $\boldsymbol{0.5275} \pm 0.1705$ & $\boldsymbol{0.5590} \pm 0.1742$ & $\boldsymbol{0.8488} \pm 0.0890$ \\
\midrule
 & FEAST & $0.4517 \pm 0.1368$ & $0.5227 \pm 0.1047$ & $0.5764 \pm 0.0992$ & $0.4345 \pm 0.1668$ & $0.5191 \pm 0.1722$ & $0.8065 \pm 0.1061$ \\
CONCH v1.5 & HEXST & $0.4839 \pm 0.1429$ & $0.5482 \pm 0.1083$ & $0.5559 \pm 0.0899$ & N/A & $0.4924 \pm 0.1696$ & $0.7968 \pm 0.1148$ \\
 & FRECKLE & $\boldsymbol{0.4483} \pm 0.1331$ & $\boldsymbol{0.5191} \pm 0.1009$ & $\boldsymbol{0.5798} \pm 0.1042$ & $\boldsymbol{0.5089} \pm 0.1692$ & $\boldsymbol{0.5456} \pm 0.1737$ & $\boldsymbol{0.8289} \pm 0.0946$ \\
\midrule
 & FEAST & $0.4454 \pm 0.1291$ & $0.5184 \pm 0.1004$ & $0.5787 \pm 0.0987$ & $0.4093 \pm 0.1659$ & $0.5180 \pm 0.1764$ & $0.7884 \pm 0.1092$ \\
KEEP & HEXST & $0.4735 \pm 0.1435$ & $0.5363 \pm 0.1027$ & $0.5625 \pm 0.0996$ & N/A & $0.5046 \pm 0.1664$ & $0.7894 \pm 0.1229$ \\
 & FRECKLE & $\boldsymbol{0.4410} \pm 0.1318$ & $\boldsymbol{0.5116} \pm 0.0994$ & $\boldsymbol{0.5840} \pm 0.1060$ & $\boldsymbol{0.5030} \pm 0.1790$ & $\boldsymbol{0.5289} \pm 0.1805$ & $\boldsymbol{0.8209} \pm 0.0971$ \\
\midrule
 & FEAST & $0.4495 \pm 0.1315$ & $0.5222 \pm 0.1053$ & $0.5788 \pm 0.0961$ & $0.3744 \pm 0.1631$ & $0.5201 \pm 0.1699$ & $0.7993 \pm 0.0997$ \\
Virchow & HEXST & $0.4867 \pm 0.1517$ & $0.5509 \pm 0.1129$ & $0.5513 \pm 0.0987$ & N/A & $0.5033 \pm 0.1680$ & $0.7961 \pm 0.1103$ \\
 & FRECKLE & $\boldsymbol{0.4413} \pm 0.1307$ & $\boldsymbol{0.5160} \pm 0.1035$ & $\boldsymbol{0.5886} \pm 0.1022$ & $\boldsymbol{0.4819} \pm 0.1680$ & $\boldsymbol{0.5410} \pm 0.1659$ & $\boldsymbol{0.8230} \pm 0.1011$ \\
\bottomrule
\end{tabular}
\end{table*}

%% file: tables/results_components.tex
\begin{table*}[t]
\centering
\footnotesize
\setlength{\tabcolsep}{3.0pt}

\caption{Dataset-resolved component ablation,
expanding the three configurations in
Table~3 of the main paper.
Values are eight-fold means $\pm$
sample standard deviations.}

\label{tab:supp_components}
\begin{tabular}{@{}llcccccc@{}}
\toprule
Dataset & Configuration & MSE$\downarrow$ & MAE$\downarrow$ & PCC$\uparrow$ & $\mathrm{RSA}_{\mathrm{emb}}\uparrow$ & $\mathrm{RSA}_{\mathrm{spot}}\uparrow$ & $\mathrm{RSA}_{\mathrm{gene}}\uparrow$ \\
\midrule
 & CLS-only; no KL & $0.1165 \pm 0.0148$ & $0.2638 \pm 0.0217$ & $0.7198 \pm 0.0362$ & $0.2811 \pm 0.0553$ & $0.3352 \pm 0.0577$ & $\boldsymbol{0.4622} \pm 0.0443$ \\
ST-Net & Regional; no KL & $\boldsymbol{0.1113} \pm 0.0137$ & $\boldsymbol{0.2564} \pm 0.0198$ & $0.7302 \pm 0.0320$ & $0.3050 \pm 0.0574$ & $\boldsymbol{0.3604} \pm 0.0502$ & $0.4451 \pm 0.0219$ \\
 & Regional + KL & $0.1120 \pm 0.0131$ & $0.2573 \pm 0.0177$ & $\boldsymbol{0.7305} \pm 0.0319$ & $\boldsymbol{0.3639} \pm 0.0574$ & $0.3603 \pm 0.0566$ & $0.4372 \pm 0.0239$ \\
\midrule
 & CLS-only; no KL & $0.5802 \pm 0.1245$ & $0.5822 \pm 0.0699$ & $0.5483 \pm 0.0653$ & $0.5507 \pm 0.0320$ & $0.5849 \pm 0.0414$ & $0.6920 \pm 0.0619$ \\
HER2ST & Regional; no KL & $0.5690 \pm 0.1230$ & $0.5779 \pm 0.0723$ & $0.5647 \pm 0.0617$ & $0.5119 \pm 0.0294$ & $\boldsymbol{0.5963} \pm 0.0432$ & $0.6870 \pm 0.0605$ \\
 & Regional + KL & $\boldsymbol{0.5669} \pm 0.1207$ & $\boldsymbol{0.5763} \pm 0.0711$ & $\boldsymbol{0.5677} \pm 0.0627$ & $\boldsymbol{0.5602} \pm 0.0243$ & $0.5955 \pm 0.0339$ & $\boldsymbol{0.7036} \pm 0.0475$ \\
\midrule
 & CLS-only; no KL & $0.4522 \pm 0.1348$ & $0.5243 \pm 0.1087$ & $0.5725 \pm 0.1021$ & $0.5019 \pm 0.1875$ & $0.5292 \pm 0.1747$ & $0.8210 \pm 0.1008$ \\
SCC & Regional; no KL & $\boldsymbol{0.4396} \pm 0.1288$ & $\boldsymbol{0.5135} \pm 0.0969$ & $0.5952 \pm 0.0949$ & $0.4793 \pm 0.1716$ & $0.5554 \pm 0.1720$ & $0.8323 \pm 0.0992$ \\
 & Regional + KL & $0.4410 \pm 0.1309$ & $0.5140 \pm 0.1004$ & $\boldsymbol{0.5954} \pm 0.0977$ & $\boldsymbol{0.5275} \pm 0.1705$ & $\boldsymbol{0.5590} \pm 0.1742$ & $\boldsymbol{0.8488} \pm 0.0890$ \\
\bottomrule
\end{tabular}
\end{table*}

%% file: tables/results_partition.tex
\begin{table*}[t]
\centering
\footnotesize
\setlength{\tabcolsep}{3.4pt}
\caption{Dataset-resolved regional partition analysis, expanding main-paper Table~4. All displayed variants use relational KL. Values are eight-fold means $\pm$ sample standard deviations. }
\label{tab:supp_partition}
\begin{tabular}{@{}llcccccc@{}}
\toprule
Dataset & Configuration & MSE$\downarrow$ & MAE$\downarrow$ & PCC$\uparrow$ & $\mathrm{RSA}_{\mathrm{emb}}\uparrow$ & $\mathrm{RSA}_{\mathrm{spot}}\uparrow$ & $\mathrm{RSA}_{\mathrm{gene}}\uparrow$ \\
\midrule
 & CLS-only & $0.1150 \pm 0.0146$ & $0.2628 \pm 0.0206$ & $0.7222 \pm 0.0363$ & $0.3503 \pm 0.0533$ & $0.3382 \pm 0.0597$ & $\boldsymbol{0.4490} \pm 0.0524$ \\
 & $1\times1$ & $0.1112 \pm 0.0143$ & $\boldsymbol{0.2562} \pm 0.0204$ & $0.7308 \pm 0.0336$ & $0.3583 \pm 0.0571$ & $0.3571 \pm 0.0510$ & $0.4413 \pm 0.0196$ \\
ST-Net & $2\times2$ & $0.1120 \pm 0.0131$ & $0.2573 \pm 0.0177$ & $0.7305 \pm 0.0319$ & $0.3639 \pm 0.0574$ & $\boldsymbol{0.3603} \pm 0.0566$ & $0.4372 \pm 0.0239$ \\
 & $4\times4$ & $\boldsymbol{0.1105} \pm 0.0139$ & $0.2562 \pm 0.0188$ & $\boldsymbol{0.7335} \pm 0.0330$ & $\boldsymbol{0.3654} \pm 0.0595$ & $0.3555 \pm 0.0526$ & $0.4178 \pm 0.0411$ \\
 & $8\times8$ & $0.1157 \pm 0.0113$ & $0.2639 \pm 0.0141$ & $0.7198 \pm 0.0376$ & $0.3588 \pm 0.0581$ & $0.3536 \pm 0.0601$ & $0.4124 \pm 0.0244$ \\
\midrule
 & CLS-only & $0.5802 \pm 0.1253$ & $0.5858 \pm 0.0746$ & $0.5516 \pm 0.0624$ & $\boldsymbol{0.5792} \pm 0.0298$ & $0.5792 \pm 0.0401$ & $0.6905 \pm 0.0603$ \\
 & $1\times1$ & $\boldsymbol{0.5653} \pm 0.1176$ & $\boldsymbol{0.5731} \pm 0.0659$ & $0.5627 \pm 0.0626$ & $0.5554 \pm 0.0320$ & $\boldsymbol{0.5959} \pm 0.0475$ & $0.6928 \pm 0.0660$ \\
HER2ST & $2\times2$ & $0.5669 \pm 0.1207$ & $0.5763 \pm 0.0711$ & $\boldsymbol{0.5677} \pm 0.0627$ & $0.5602 \pm 0.0243$ & $0.5955 \pm 0.0339$ & $\boldsymbol{0.7036} \pm 0.0475$ \\
 & $4\times4$ & $0.5672 \pm 0.1176$ & $0.5744 \pm 0.0734$ & $0.5603 \pm 0.0681$ & $0.5487 \pm 0.0240$ & $0.5879 \pm 0.0394$ & $0.6995 \pm 0.0379$ \\
 & $8\times8$ & $0.5783 \pm 0.1331$ & $0.5866 \pm 0.0820$ & $0.5522 \pm 0.0590$ & $0.5244 \pm 0.0382$ & $0.5813 \pm 0.0392$ & $0.6919 \pm 0.0552$ \\
\midrule
 & CLS-only & $0.4505 \pm 0.1321$ & $0.5228 \pm 0.1015$ & $0.5770 \pm 0.1035$ & $\boldsymbol{0.5600} \pm 0.1801$ & $0.5358 \pm 0.1750$ & $0.8061 \pm 0.1307$ \\
 & $1\times1$ & $\boldsymbol{0.4363} \pm 0.1298$ & $\boldsymbol{0.5107} \pm 0.1020$ & $0.5946 \pm 0.0974$ & $0.5232 \pm 0.1711$ & $0.5519 \pm 0.1715$ & $0.8273 \pm 0.0972$ \\
SCC & $2\times2$ & $0.4410 \pm 0.1309$ & $0.5140 \pm 0.1004$ & $\boldsymbol{0.5954} \pm 0.0977$ & $0.5275 \pm 0.1705$ & $\boldsymbol{0.5590} \pm 0.1742$ & $\boldsymbol{0.8488} \pm 0.0890$ \\
 & $4\times4$ & $0.4393 \pm 0.1265$ & $0.5149 \pm 0.0965$ & $0.5921 \pm 0.0978$ & $0.5080 \pm 0.1668$ & $0.5462 \pm 0.1746$ & $0.8301 \pm 0.0942$ \\
 & $8\times8$ & $0.4458 \pm 0.1304$ & $0.5209 \pm 0.0984$ & $0.5858 \pm 0.0864$ & $0.4794 \pm 0.1622$ & $0.5345 \pm 0.1818$ & $0.8155 \pm 0.0986$ \\
\bottomrule
\end{tabular}
\end{table*}

%% file: tables/results_lambda.tex
\begin{table*}[t]
\centering
\footnotesize
\setlength{\tabcolsep}{3.4pt}
\caption{Dataset-resolved sensitivity to $\lambda_{\max}$, expanding main-paper Table~5. Values are eight-fold means $\pm$ sample standard deviations. }
\label{tab:supp_lambda}
\begin{tabular}{@{}llcccccc@{}}
\toprule
Dataset & Configuration & MSE$\downarrow$ & MAE$\downarrow$ & PCC$\uparrow$ & $\mathrm{RSA}_{\mathrm{emb}}\uparrow$ & $\mathrm{RSA}_{\mathrm{spot}}\uparrow$ & $\mathrm{RSA}_{\mathrm{gene}}\uparrow$ \\
\midrule
 & $0.01$ & $0.1112 \pm 0.0139$ & $0.2570 \pm 0.0201$ & $0.7317 \pm 0.0324$ & $0.3171 \pm 0.0552$ & $0.3570 \pm 0.0545$ & $0.4335 \pm 0.0434$ \\
 & $0.02$ & $\boldsymbol{0.1111} \pm 0.0144$ & $0.2574 \pm 0.0214$ & $\boldsymbol{0.7326} \pm 0.0321$ & $0.3376 \pm 0.0571$ & $0.3535 \pm 0.0501$ & $0.4456 \pm 0.0272$ \\
ST-Net & $0.05$ & $0.1120 \pm 0.0131$ & $0.2573 \pm 0.0177$ & $0.7305 \pm 0.0319$ & $0.3639 \pm 0.0574$ & $0.3603 \pm 0.0566$ & $0.4372 \pm 0.0239$ \\
 & $0.10$ & $0.1116 \pm 0.0135$ & $\boldsymbol{0.2563} \pm 0.0184$ & $0.7302 \pm 0.0330$ & $0.3866 \pm 0.0579$ & $\boldsymbol{0.3615} \pm 0.0528$ & $0.4426 \pm 0.0219$ \\
 & $0.20$ & $0.1120 \pm 0.0132$ & $0.2567 \pm 0.0190$ & $0.7293 \pm 0.0288$ & $\boldsymbol{0.3922} \pm 0.0562$ & $0.3585 \pm 0.0577$ & $\boldsymbol{0.4527} \pm 0.0278$ \\
\midrule
 & $0.01$ & $0.5698 \pm 0.1242$ & $0.5802 \pm 0.0753$ & $0.5617 \pm 0.0577$ & $0.5180 \pm 0.0282$ & $0.5926 \pm 0.0379$ & $0.6909 \pm 0.0519$ \\
 & $0.02$ & $0.5672 \pm 0.1192$ & $0.5796 \pm 0.0713$ & $0.5628 \pm 0.0637$ & $0.5310 \pm 0.0230$ & $0.5894 \pm 0.0407$ & $0.6907 \pm 0.0564$ \\
HER2ST & $0.05$ & $\boldsymbol{0.5669} \pm 0.1207$ & $\boldsymbol{0.5763} \pm 0.0711$ & $\boldsymbol{0.5677} \pm 0.0627$ & $0.5602 \pm 0.0243$ & $0.5955 \pm 0.0339$ & $\boldsymbol{0.7036} \pm 0.0475$ \\
 & $0.10$ & $0.5672 \pm 0.1200$ & $0.5795 \pm 0.0756$ & $0.5612 \pm 0.0613$ & $0.5774 \pm 0.0271$ & $\boldsymbol{0.5976} \pm 0.0424$ & $0.6970 \pm 0.0656$ \\
 & $0.20$ & $0.5693 \pm 0.1237$ & $0.5791 \pm 0.0734$ & $0.5579 \pm 0.0667$ & $\boldsymbol{0.5813} \pm 0.0249$ & $0.5942 \pm 0.0393$ & $0.6921 \pm 0.0531$ \\
\midrule
 & $0.01$ & $0.4409 \pm 0.1321$ & $0.5161 \pm 0.1033$ & $0.5923 \pm 0.0965$ & $0.4883 \pm 0.1660$ & $0.5514 \pm 0.1805$ & $0.8325 \pm 0.0927$ \\
 & $0.02$ & $\boldsymbol{0.4380} \pm 0.1303$ & $0.5158 \pm 0.1043$ & $0.5938 \pm 0.0943$ & $0.4973 \pm 0.1700$ & $0.5571 \pm 0.1748$ & $0.8308 \pm 0.0972$ \\
SCC & $0.05$ & $0.4410 \pm 0.1309$ & $\boldsymbol{0.5140} \pm 0.1004$ & $\boldsymbol{0.5954} \pm 0.0977$ & $0.5275 \pm 0.1705$ & $\boldsymbol{0.5590} \pm 0.1742$ & $\boldsymbol{0.8488} \pm 0.0890$ \\
 & $0.10$ & $0.4381 \pm 0.1288$ & $0.5179 \pm 0.0991$ & $0.5904 \pm 0.0983$ & $0.5405 \pm 0.1731$ & $0.5496 \pm 0.1752$ & $0.8250 \pm 0.0950$ \\
 & $0.20$ & $0.4392 \pm 0.1276$ & $0.5180 \pm 0.0978$ & $0.5905 \pm 0.0985$ & $\boldsymbol{0.5655} \pm 0.1661$ & $0.5490 \pm 0.1751$ & $0.8320 \pm 0.1003$ \\
\bottomrule
\end{tabular}
\end{table*}

%% file: tables/prediction_rsa.tex
\begin{minipage}{\textwidth}
\centering\small
\setlength{\tabcolsep}{5.4pt}
\captionsetup{type=table}
\caption{Numeric results underlying main-paper Figure 4. Each entry is a mean $\pm$ sample standard deviation over eight folds. The table uses the selected checkpoints and slide populations of the main-paper figure.}
\label{tab:supp_prediction_rsa}
\begin{tabular}{@{}lcccccc@{}}
\toprule
& \multicolumn{2}{c}{ST-Net} & \multicolumn{2}{c}{HER2ST} & \multicolumn{2}{c}{SCC} \\
\cmidrule(lr){2-3}\cmidrule(lr){4-5}\cmidrule(lr){6-7}
Method & \rsaspot & \rsagene & \rsaspot & \rsagene & \rsaspot & \rsagene \\
\midrule
FEAST & \meanstd{0.3513}{0.0566} & \meanstd{0.3537}{0.0241} & \meanstd{0.5765}{0.0357} & \meanstd{0.6661}{0.0507} & \meanstd{0.5518}{0.1691} & \meanstd{0.8089}{0.1041} \\
HEXST & \meanstd{0.3504}{0.0641} & \meanstd{0.4288}{0.0576} & \meanstd{0.5862}{0.0438} & \meanstd{0.6972}{0.0598} & \meanstd{0.5243}{0.1709} & \meanstd{0.7992}{0.1189} \\
HiFusion & \meanstd{0.2158}{0.0426} & \meanstd{0.3596}{0.0231} & \meanstd{0.4983}{0.0373} & \meanstd{0.6779}{0.0620} & \meanstd{0.4226}{0.2015} & \meanstd{0.8108}{0.0814} \\
FRECKLE & \meanstd{\mathbf{0.3603}}{0.0566} & \meanstd{\mathbf{0.4372}}{0.0239} & \meanstd{\mathbf{0.5955}}{0.0339} & \meanstd{\mathbf{0.7036}}{0.0475} & \meanstd{\mathbf{0.5590}}{0.1742} & \meanstd{\mathbf{0.8488}}{0.0890} \\
\bottomrule
\end{tabular}
\end{minipage}

%% file: tables/genes_stnet.tex
\begin{table*}[p]
\centering
\footnotesize
\setlength{\tabcolsep}{3pt}
\renewcommand{\arraystretch}{1.05}
\caption{The 250 target genes for ST-Net, listed in the column order of the processed expression targets used in our experiments.}
\label{tab:genes_stnet}
\begin{tabular*}{\textwidth}{@{\extracolsep{\fill}}rlrlrlrlrl@{}}
\toprule
Index & Gene & Index & Gene & Index & Gene & Index & Gene & Index & Gene \\
\midrule
1 & RPS3 & 51 & RPL11 & 101 & SYNGR2 & 151 & TIMP1 & 201 & ZNF90 \\
2 & IGLL5 & 52 & P4HB & 102 & PPP1CA & 152 & H1-10 & 202 & C12orf57 \\
3 & RPLP1 & 53 & RPS6 & 103 & HLA-E & 153 & RPS23 & 203 & TLE5 \\
4 & TFF3 & 54 & CST3 & 104 & TAGLN & 154 & COX8A & 204 & SEC61A1 \\
5 & RPS18 & 55 & FTH1 & 105 & RPL9 & 155 & KRT8 & 205 & SDC1 \\
6 & GAPDH & 56 & RPS4X & 106 & CD63 & 156 & LY6E & 206 & PLD3 \\
7 & TMSB10 & 57 & SSR4 & 107 & RPS3A & 157 & ENO1 & 207 & SPDEF \\
8 & RPLP2 & 58 & RPL30 & 108 & LGALS3BP & 158 & GRN & 208 & ARHGDIA \\
9 & RPS14 & 59 & ERBB2 & 109 & IGFBP2 & 159 & PTPRF & 209 & IFI6 \\
10 & RPL37A & 60 & APOE & 110 & BST2 & 160 & RPL7 & 210 & LAPTM5 \\
11 & RPS19 & 61 & AZGP1 & 111 & TPT1 & 161 & UBB & 211 & RPL41 \\
12 & RPL28 & 62 & RPL3 & 112 & EDF1 & 162 & BSG & 212 & CLU \\
13 & KRT19 & 63 & COX6C & 113 & RPS25 & 163 & ELOB & 213 & GNAI2 \\
14 & RPL8 & 64 & HLA-C & 114 & ATP6V0B & 164 & COX6B1 & 214 & PFDN5 \\
15 & RPL13 & 65 & FAU & 115 & TAPBP & 165 & TMSB4X & 215 & RPL39 \\
16 & RPL19 & 66 & RPS9 & 116 & GRINA & 166 & C1QA & 216 & SSR2 \\
17 & ACTB & 67 & EEF2 & 117 & XBP1 & 167 & PRSS8 & 217 & COX4I1 \\
18 & RPL36 & 68 & B2M & 118 & S100A11 & 168 & RPL5 & 218 & RHOC \\
19 & RPL18A & 69 & RPS5 & 119 & NBEAL1 & 169 & UQCR11 & 219 & JUP \\
20 & RPL35 & 70 & RPL12 & 120 & AEBP1 & 170 & RPS7 & 220 & EIF4G1 \\
21 & RPL18 & 71 & ACTG1 & 121 & CCND1 & 171 & A2M & 221 & FXYD3 \\
22 & RPS2 & 72 & RPS27A & 122 & OAZ1 & 172 & RPS15A & 222 & TSPO \\
23 & RPS12 & 73 & RPL37 & 123 & RPL14 & 173 & VIM & 223 & UQCRQ \\
24 & RPS21 & 74 & RPL23 & 124 & TAGLN2 & 174 & S100A6 & 224 & COL1A2 \\
25 & RACK1 & 75 & HLA-A & 125 & FN1 & 175 & NDUFA11 & 225 & RPL10A \\
26 & RPL13A & 76 & RPL31 & 126 & PPDPF & 176 & PSMD3 & 226 & S100A8 \\
27 & CTSD & 77 & RPL29 & 127 & BCAP31 & 177 & EVL & 227 & SELENOW \\
28 & FTL & 78 & RPL7A & 128 & IFITM3 & 178 & APOC1 & 228 & TPI1 \\
29 & PFN1 & 79 & IFI27 & 129 & PRDX1 & 179 & H3-3B & 229 & ATP5MC2 \\
30 & MGP & 80 & PABPC1 & 130 & BGN & 180 & ATP5F1E & 230 & PTMS \\
31 & RPS15 & 81 & CD74 & 131 & GNAS & 181 & PLXNB2 & 231 & IGFBP5 \\
32 & RPS11 & 82 & BEST1 & 132 & PTMA & 182 & MYL9 & 232 & LGALS1 \\
33 & RPS16 & 83 & RPL32 & 133 & UBC & 183 & TUBA1B & 233 & SPINT2 \\
34 & HLA-B & 84 & FASN & 134 & MZT2A & 184 & CTSB & 234 & RPSA \\
35 & UBA52 & 85 & S100A9 & 135 & SLC25A6 & 185 & ISG15 & 235 & GSTP1 \\
36 & NHERF1 & 86 & GPX4 & 136 & RPS20 & 186 & FLNA & 236 & CHCHD2 \\
37 & RPS17 & 87 & RPL15 & 137 & HSP90AB1 & 187 & RPS13 & 237 & EIF5A \\
38 & PSAP & 88 & RPL27 & 138 & RPS10 & 188 & NDUFB9 & 238 & COX5B \\
39 & RPLP0 & 89 & MZT2B & 139 & MYL6 & 189 & EIF4A1 & 239 & ATG10 \\
40 & SERF2 & 90 & RPL23A & 140 & CLDN3 & 190 & POLR2L & 240 & RPL6 \\
41 & RPS27 & 91 & HSPB1 & 141 & ATP6AP1 & 191 & CYBA & 241 & EEF1A1 \\
42 & RPS8 & 92 & MALAT1 & 142 & PRDX2 & 192 & CRIP2 & 242 & CAPNS1 \\
43 & RPL27A & 93 & RPS24 & 143 & RPL24 & 193 & EEF1D & 243 & LMAN2 \\
44 & MUC1 & 94 & COL1A1 & 144 & GNB2 & 194 & ATP1A1 & 244 & UBE2M \\
45 & RPS28 & 95 & C4B & 145 & RPL34 & 195 & ELF3 & 245 & SPARC \\
46 & H2AJ & 96 & KRT18 & 146 & RPL4 & 196 & TUFM & 246 & EIF3C \\
47 & RPL10 & 97 & CFL1 & 147 & LMNA & 197 & SH3BGRL3 & 247 & GAS5 \\
48 & CALR & 98 & CD81 & 148 & NDUFA13 & 198 & STARD10 & 248 & TUBB \\
49 & RPS29 & 99 & ALDOA & 149 & HLA-DRA & 199 & C3 & 249 & ACTN4 \\
50 & RPL38 & 100 & RPL35A & 150 & SNHG25 & 200 & GUK1 & 250 & IGFBP4 \\
\bottomrule
\end{tabular*}
\end{table*}

%% file: tables/genes_her2st.tex
\begin{table*}[p]
\centering
\footnotesize
\setlength{\tabcolsep}{3pt}
\renewcommand{\arraystretch}{1.05}
\caption{The 250 target genes for HER2ST, listed in the column order of the processed expression targets used in our experiments.}
\label{tab:genes_her2st}
\begin{tabular*}{\textwidth}{@{\extracolsep{\fill}}rlrlrlrlrl@{}}
\toprule
Index & Gene & Index & Gene & Index & Gene & Index & Gene & Index & Gene \\
\midrule
1 & IGKC & 51 & COL1A2 & 101 & PLD3 & 151 & LASP1 & 201 & PEBP1 \\
2 & TMSB10 & 52 & PHB & 102 & ADAM15 & 152 & CD99 & 202 & COPS9 \\
3 & ERBB2 & 53 & TAGLN2 & 103 & C1QA & 153 & COL6A2 & 203 & ATP5G2 \\
4 & IGHG3 & 54 & HLA-E & 104 & AES & 154 & H1FX & 204 & ATP6AP1 \\
5 & IGLC2 & 55 & HLA-C & 105 & TSPO & 155 & RALY & 205 & MYH9 \\
6 & IGHA1 & 56 & KRT7 & 106 & MLLT6 & 156 & UBE2M & 206 & LSM4 \\
7 & GAPDH & 57 & CD63 & 107 & TAPBP & 157 & SPARC & 207 & COX8A \\
8 & ACTB & 58 & SYNGR2 & 108 & SCAND1 & 158 & ATG10 & 208 & UQCR11 \\
9 & IGLC3 & 59 & STARD3 & 109 & ATP1A1 & 159 & HSP90AB1 & 209 & ATP5B \\
10 & IGHM & 60 & PABPC1 & 110 & CD81 & 160 & ORMDL3 & 210 & DHCR24 \\
11 & SERF2 & 61 & GPX4 & 111 & SEC61A1 & 161 & LMAN2 & 211 & PTBP1 \\
12 & PSMB3 & 62 & GRB7 & 112 & CLDN3 & 162 & CHCHD2 & 212 & EIF3B \\
13 & PFN1 & 63 & SLC25A6 & 113 & PPDPF & 163 & COX7C & 213 & NDUFA3 \\
14 & ACTG1 & 64 & AEBP1 & 114 & S100A14 & 164 & ARHGDIA & 214 & FKBP2 \\
15 & KRT19 & 65 & GNAS & 115 & BGN & 165 & VMP1 & 215 & MMACHC \\
16 & RACK1 & 66 & NDUFB9 & 116 & C3 & 166 & UBC & 216 & RABAC1 \\
17 & MUCL1 & 67 & EDF1 & 117 & MZT2B & 167 & IGFBP2 & 217 & ISG15 \\
18 & CISD3 & 68 & CRIP2 & 118 & S100A8 & 168 & COPE & 218 & PTMA \\
19 & APOE & 69 & DDX5 & 119 & MDK & 169 & NUPR1 & 219 & RRBP1 \\
20 & MIEN1 & 70 & OAZ1 & 120 & PFDN5 & 170 & PERP & 220 & POSTN \\
21 & SSR4 & 71 & EIF4G1 & 121 & H2AFJ & 171 & KRT81 & 221 & C1QB \\
22 & CALR & 72 & LMNA & 122 & SH3BGRL3 & 172 & PPP1R1B & 222 & BCAP31 \\
23 & PSAP & 73 & GNB2 & 123 & ENO1 & 173 & LGALS3BP & 223 & PSMB4 \\
24 & CTSD & 74 & CST3 & 124 & XBP1 & 174 & SSR2 & 224 & LAPTM4A \\
25 & FTL & 75 & PCGF2 & 125 & CYBA & 175 & KIAA0100 & 225 & INTS1 \\
26 & FTH1 & 76 & SDC1 & 126 & COX6B1 & 176 & MYL9 & 226 & FNBP1L \\
27 & TPT1 & 77 & S100A11 & 127 & TRAF4 & 177 & CIB1 & 227 & JTB \\
28 & PTPRF & 78 & PRDX1 & 128 & CD24 & 178 & IDH2 & 228 & NBL1 \\
29 & UBA52 & 79 & GRINA & 129 & PRSS8 & 179 & STARD10 & 229 & HM13 \\
30 & P4HB & 80 & ATP6V0B & 130 & MMP14 & 180 & LGALS1 & 230 & SLC2A4RG \\
31 & BEST1 & 81 & TFF3 & 131 & MUC1 & 181 & COX6C & 231 & ROMO1 \\
32 & HLA-B & 82 & HLA-DRA & 132 & VIM & 182 & GRN & 232 & SERINC2 \\
33 & FAU & 83 & EEF1D & 133 & MIDN & 183 & MAPKAPK2 & 233 & NDUFA11 \\
34 & SLC9A3R1 & 84 & AZGP1 & 134 & SPINT2 & 184 & GNAI2 & 234 & RHOC \\
35 & FN1 & 85 & PPP1CA & 135 & BST2 & 185 & KDELR1 & 235 & TXNIP \\
36 & COL1A1 & 86 & FLNA & 136 & TIMP1 & 186 & COL18A1 & 236 & TYMP \\
37 & EEF2 & 87 & COL3A1 & 137 & GUK1 & 187 & UQCRQ & 237 & NACA \\
38 & IGHG4 & 88 & ATP5E & 138 & ACTN4 & 188 & COX5B & 238 & HSP90B1 \\
39 & CALML5 & 89 & SPDEF & 139 & CTSB & 189 & ELOVL1 & 239 & SNRPB \\
40 & CD74 & 90 & AP000769.1 & 140 & COX4I1 & 190 & CHPF & 240 & PFKL \\
41 & B2M & 91 & ALDOA & 141 & CCT3 & 191 & CLDN4 & 241 & VCP \\
42 & FASN & 92 & PLXNB2 & 142 & HNRNPA2B1 & 192 & C12orf57 & 242 & ERGIC1 \\
43 & S100A9 & 93 & TAGLN & 143 & SEPW1 & 193 & LGALS3 & 243 & NUCKS1 \\
44 & MGP & 94 & TUBA1B & 144 & LY6E & 194 & HSP90AA1 & 244 & PSMD8 \\
45 & CFL1 & 95 & APOC1 & 145 & SCD & 195 & JUP & 245 & CALM2 \\
46 & PSMD3 & 96 & PRRC2A & 146 & HSPB1 & 196 & A2M & 246 & AP2S1 \\
47 & IGHG1 & 97 & LAPTM5 & 147 & EIF4G2 & 197 & NDUFB7 & 247 & DBI \\
48 & HLA-A & 98 & PTMS & 148 & BSG & 198 & PGAP3 & 248 & C4orf48 \\
49 & S100A6 & 99 & KRT18 & 149 & ZYX & 199 & HSPA8 & 249 & SDF4 \\
50 & MYL6 & 100 & IFI27 & 150 & TUBB & 200 & TCEB2 & 250 & TPI1 \\
\bottomrule
\end{tabular*}
\end{table*}

%% file: tables/genes_scc.tex
\begin{table*}[p]
\centering
\footnotesize
\setlength{\tabcolsep}{3pt}
\renewcommand{\arraystretch}{1.05}
\caption{The 250 target genes for SCC, listed in the column order of the processed expression targets used in our experiments.}
\label{tab:genes_scc}
\begin{tabular*}{\textwidth}{@{\extracolsep{\fill}}rlrlrlrlrl@{}}
\toprule
Index & Gene & Index & Gene & Index & Gene & Index & Gene & Index & Gene \\
\midrule
1 & S100A8 & 51 & MT-CYB & 101 & CALML5 & 151 & RPL14 & 201 & KLK7 \\
2 & KRT6A & 52 & RPL11 & 102 & YWHAZ & 152 & UBC & 202 & CALM1 \\
3 & KRT14 & 53 & RPL27A & 103 & RPL6 & 153 & RPL5 & 203 & GNAS \\
4 & S100A9 & 54 & RPL28 & 104 & TMSB4X & 154 & CD44 & 204 & DYNLL1 \\
5 & KRT5 & 55 & MT-ND1 & 105 & RPS23 & 155 & AHNAK & 205 & FLG \\
6 & KRT6B & 56 & RPS27 & 106 & RPL12 & 156 & RPL21 & 206 & FLNA \\
7 & KRT16 & 57 & RPL32 & 107 & S100A14 & 157 & DSC3 & 207 & DST \\
8 & KRT6C & 58 & CSTA & 108 & RPS4X & 158 & CNFN & 208 & SLC2A1 \\
9 & KRT17 & 59 & RPL34 & 109 & UBA52 & 159 & CD24 & 209 & PSAP \\
10 & MT-CO3 & 60 & RPL31 & 110 & SLPI & 160 & CFL1 & 210 & EIF4G2 \\
11 & S100A7 & 61 & COL1A2 & 111 & PKP1 & 161 & COL17A1 & 211 & EEF1B2 \\
12 & MT-CO2 & 62 & RPL8 & 112 & RPL38 & 162 & HSP90AA1 & 212 & FGFBP1 \\
13 & SFN & 63 & SBSN & 113 & HLA-A & 163 & RPS16 & 213 & LGALS1 \\
14 & S100A2 & 64 & TMSB10 & 114 & RPS13 & 164 & PKM & 214 & ITGA6 \\
15 & MT-CO1 & 65 & ENO1 & 115 & LY6D & 165 & NACA & 215 & MYL12B \\
16 & ACTB & 66 & RPS14 & 116 & RPL24 & 166 & RPS5 & 216 & TPI1 \\
17 & PERP & 67 & RPL36 & 117 & ATP1B3 & 167 & ALDOA & 217 & RPL10A \\
18 & SPRR1B & 68 & SPRR2A & 118 & MYL6 & 168 & H3F3B & 218 & TMEM45A \\
19 & KRT10 & 69 & RPL39 & 119 & GJB6 & 169 & S100A16 & 219 & BTF3 \\
20 & KRT1 & 70 & GSTP1 & 120 & S100A6 & 170 & TAGLN2 & 220 & DSTN \\
21 & EEF1A1 & 71 & RPS27A & 121 & HSPB1 & 171 & HLA-C & 221 & RTN4 \\
22 & RPLP1 & 72 & JUP & 122 & RPL18 & 172 & TRIM29 & 222 & HNRNPA2B1 \\
23 & LGALS7B & 73 & RPS19 & 123 & MT-ND2 & 173 & LYPD3 & 223 & LAD1 \\
24 & LGALS7 & 74 & RPL37 & 124 & SDC1 & 174 & FAU & 224 & ATP1A1 \\
25 & COL1A1 & 75 & RPL27 & 125 & IVL & 175 & LMNA & 225 & SERPINB3 \\
26 & FABP5 & 76 & RPL3 & 126 & FTL & 176 & SPINK5 & 226 & PRDX1 \\
27 & RPS12 & 77 & RPS29 & 127 & RPS3A & 177 & SPRR2E & 227 & COL6A1 \\
28 & HLA-B & 78 & COL3A1 & 128 & RPL10 & 178 & RPL22 & 228 & ATP5E \\
29 & MT-ND4 & 79 & RPS11 & 129 & RPS15A & 179 & KRT2 & 229 & PPDPF \\
30 & RPLP2 & 80 & CSTB & 130 & PI3 & 180 & CST3 & 230 & TYMP \\
31 & ACTG1 & 81 & RPL9 & 131 & RPL18A & 181 & DSG3 & 231 & CD63 \\
32 & GJB2 & 82 & RACK1 & 132 & S100A10 & 182 & CLCA2 & 232 & EIF5A \\
33 & B2M & 83 & ANXA2 & 133 & RPS7 & 183 & RPSA & 233 & YWHAQ \\
34 & TPT1 & 84 & RPL7A & 134 & S100A7A & 184 & DSG1 & 234 & PGK1 \\
35 & RPL13 & 85 & RPL23 & 135 & RPL29 & 185 & RPS9 & 235 & HLA-E \\
36 & MT-ATP6 & 86 & RPL19 & 136 & RPL26 & 186 & NDRG1 & 236 & IFITM3 \\
37 & RPS24 & 87 & S100A11 & 137 & RPL41 & 187 & AC090498.1 & 237 & RPS26 \\
38 & PFN1 & 88 & RPS2 & 138 & RPL4 & 188 & GRN & 238 & IGFBP4 \\
39 & KRTDAP & 89 & RPS28 & 139 & RPL7 & 189 & TXN & 239 & OAZ1 \\
40 & RPS6 & 90 & EEF2 & 140 & SPARC & 190 & HSPA8 & 240 & NPM1 \\
41 & DMKN & 91 & ANXA1 & 141 & VIM & 191 & TGFBI & 241 & LCE3D \\
42 & RPLP0 & 92 & CD74 & 142 & PTMA & 192 & CTSB & 242 & FXYD3 \\
43 & MT-ND3 & 93 & PABPC1 & 143 & RPS20 & 193 & SPRR2D & 243 & MT2A \\
44 & RPL37A & 94 & LDHA & 144 & MMP1 & 194 & HLA-DRA & 244 & COL6A2 \\
45 & DSP & 95 & RPS3 & 145 & SH3BGRL3 & 195 & ACTN4 & 245 & POLR2L \\
46 & CXCL14 & 96 & RPL35A & 146 & RPL15 & 196 & RPS21 & 246 & CD59 \\
47 & RPS18 & 97 & DSC2 & 147 & MYH9 & 197 & EIF1 & 247 & HNRNPK \\
48 & RPS17 & 98 & AQP3 & 148 & GJA1 & 198 & CTSD & 248 & RPL35 \\
49 & RPS8 & 99 & RPS25 & 149 & ITM2B & 199 & ARPC2 & 249 & TMBIM6 \\
50 & RPL13A & 100 & IFI27 & 150 & PPIA & 200 & CALML3 & 250 & HSP90AB1 \\
\bottomrule
\end{tabular*}
\end{table*}